\documentclass[10pt,twocolumn,letterpaper]{article}

\usepackage[OT1]{fontenc}

\usepackage[pagenumbers]{cvpr}

\usepackage{cuted} 
\usepackage{dblfloatfix}

\usepackage{placeins}

\newsavebox{\comparisonpanelbox}
\newsavebox{\comparisoncroppedbox}
\definecolor{comparisonheaderbg}{RGB}{236,236,238}
\definecolor{comparisonnb}{RGB}{18,155,64}
\definecolor{comparisongpt}{RGB}{193,129,0}
\newcommand{\comparisonwithoutfourth}[9]{%
  \begingroup
  \sbox{\comparisonpanelbox}{\includegraphics{#1}}%
  \edef\comparisonfirst{\noexpand\includegraphics[trim=0pt
    \the\dimexpr#5\ht\comparisonpanelbox\relax\space
    \the\dimexpr#2\wd\comparisonpanelbox\relax\space
    \the\dimexpr#4\ht\comparisonpanelbox\relax,clip]}%
  \edef\comparisonlast{\noexpand\includegraphics[trim=%
    \the\dimexpr#3\wd\comparisonpanelbox\relax\space
    \the\dimexpr#5\ht\comparisonpanelbox\relax\space 0pt
    \the\dimexpr#4\ht\comparisonpanelbox\relax,clip]}%
  \sbox{\comparisoncroppedbox}{%
    \comparisonfirst{#1}%
    \comparisonlast{#1}%
  }%
  \setlength{\unitlength}{\dimexpr\wd\comparisonpanelbox/#7\relax}%
  \edef\comparisonlabelx{\number\numexpr#7-1296\relax}%
  \edef\comparisontextx{\number\numexpr#7-1288\relax}%
  \resizebox{\linewidth}{!}{%
    \usebox{\comparisoncroppedbox}%
    \kern-\wd\comparisoncroppedbox
    \raisebox{\ht\comparisoncroppedbox}[0pt][0pt]{%
      \begin{picture}(0,0)
        \multiput(\comparisonlabelx,-34)(0,-#8){2}{%
          \color{comparisonheaderbg}\rule{420\unitlength}{34\unitlength}}%
        \multiput(\comparisontextx,-27)(0,-#8){2}{%
          \color{#9}\resizebox{!}{22\unitlength}{\normalfont\sffamily\bfseries #6 output}}%
      \end{picture}%
    }%
    \kern\wd\comparisoncroppedbox
  }%
  \endgroup
}

\newsavebox{\objmovegallerybox}
\newcommand{\objmovegallery}[1]{%
  \begingroup
  \sbox{\objmovegallerybox}{\includegraphics[width=\linewidth,height=0.9\textheight,keepaspectratio]{#1}}%
  \setlength{\unitlength}{\dimexpr\wd\objmovegallerybox/1430\relax}%
  \usebox{\objmovegallerybox}%
  \llap{\raisebox{\ht\objmovegallerybox}[0pt][0pt]{%
    \begin{picture}(1430,0)
      \put(248,-33){\color{white}\rule{227\unitlength}{33\unitlength}}%
      \put(361.5,-27){\makebox(0,0)[b]{\color{black}%
        \resizebox{53\unitlength}{!}{\normalfont\sffamily\bfseries Ours}}}%
    \end{picture}%
  }}%
  \endgroup
}

\usepackage{currfile} 

\usepackage{caption} 
\makeatletter
\renewcommand\paragraph{\@startsection{paragraph}{4}{\z@}%
  {1.1ex \@plus 0.4ex \@minus .2ex}{-1em}{\normalfont\normalsize\bfseries}}
\makeatother

\usepackage[normalem]{ulem}
\usepackage{arydshln} 

\definecolor{cvprblue}{rgb}{0.21,0.49,0.74}
\usepackage[pagebackref,breaklinks,colorlinks,allcolors=cvprblue]{hyperref}

\def\paperID{} 
\def\confName{CVPR}
\def\confYear{2027}

\title{Objects Have Consequences: Effect-Aware Image Layered
Decomposition for Object Removal and Insertion}

\author{%
\normalsize
Shivam Singh\textsuperscript{1}\thanks{Work done while interning at Amazon.}\kern0.45em
\thanks{Corresponding author: \href{mailto:ssing631@asu.edu}{\texttt{ssing631@asu.edu}}.}\kern0.45em,\hspace{0.5em}
Srujana Gattupalli\textsuperscript{2},\hspace{0.5em}
Samarth Gupta\textsuperscript{2},\hspace{0.5em}
Yezhou Yang\textsuperscript{1,2},\hspace{0.5em}
Vidya Narayanan\textsuperscript{2}\\[0.5em]
\normalsize\textsuperscript{1}Arizona State University\quad
\textsuperscript{2}Amazon
}

\begin{document}
\maketitle
\begin{strip}
\centering
\includegraphics[width=1.0\linewidth]{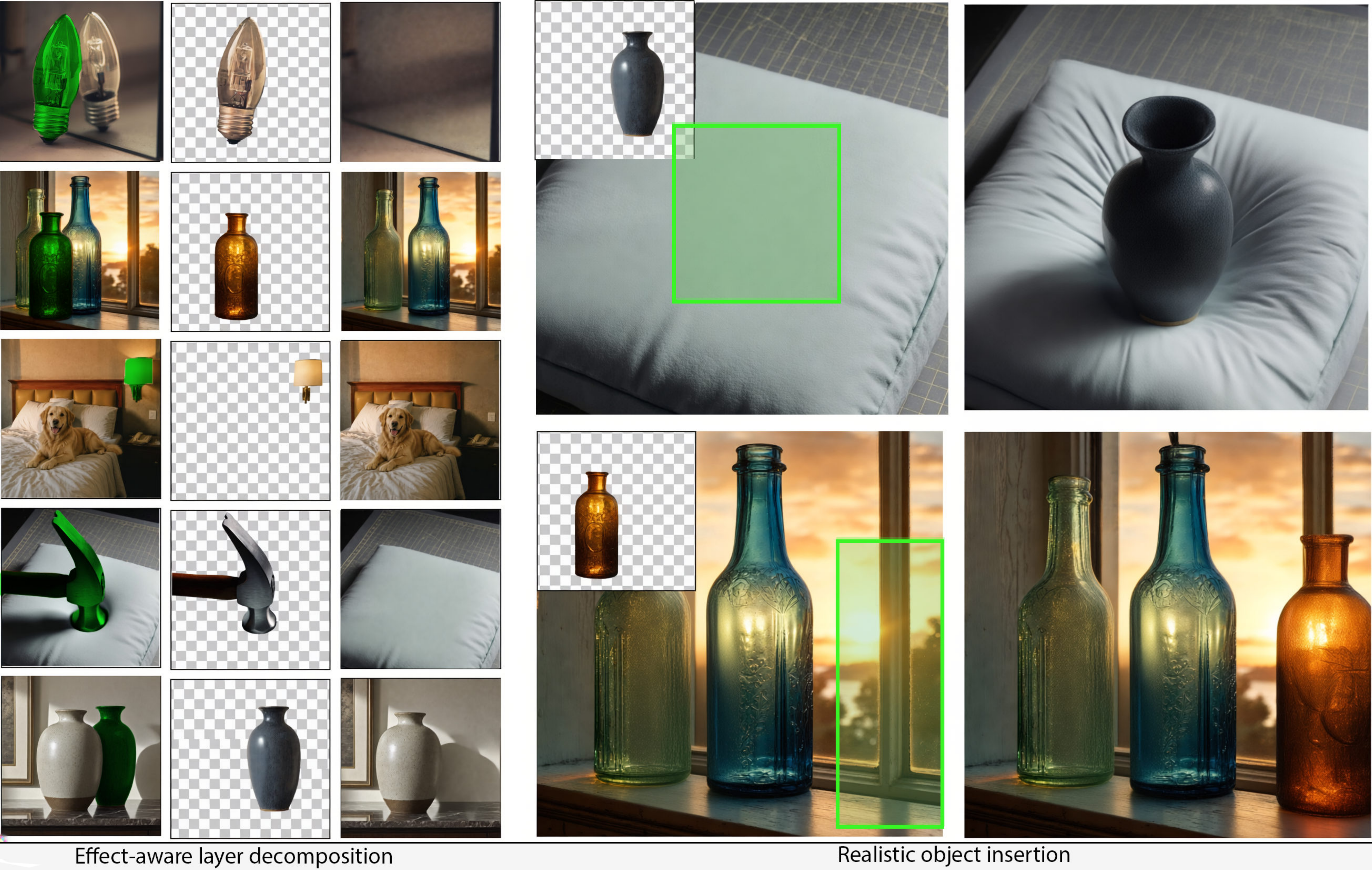}
\captionsetup{hypcap=false}
\captionof{figure}{\textbf{Effect-aware layered decomposition and editing.}
Given an image and a referring mask, our
model extracts the object as a single foreground layer and returns a clean
background in which every trace of the object along with its physical
effects is removed. The same model can then re-use the extracted object
layers to re-insert them across different scenes.}
\captionsetup{hypcap=true}
\label{fig:teaser}%
\end{strip}

\begin{abstract}

Modern creative workflows are inherently layered: editors expect to isolate, replace, insert, or remove a single object while leaving the rest of the scene untouched. Yet generative models treat every edit as a flat, single-layer regeneration, and prior mask-conditioned removal or inpainting models recover only an object's directly visible pixels: they strand cast shadows and reflections in the background, and still drift content beyond the masked region. This leads to problems in production workflows where we need to reuse a scene or object. In this work, we study how to instead decompose an image into effect-aware foreground layers over a clean, completed background. Built on a variable-layer latent-diffusion backbone, we assign each layer an explicit position on a learned layer axis so that referred objects and the reconstructed background are generated jointly in a single pass, each attending to the other while remaining confined to its own layer. This allows us to address two challenges at once, we are able to localize every object to its own layer, enabling minimal drift while editing and also making sure the effects are removed from the background. We supervise this decomposition with paired layered ground truth from camera-captured images and synthetically rendered 3D environments, which reduces dataset-creation cost while inducing faithful effect-aware separation. Our model is competitive with strong commercial systems (GPT Image 2, Nano Banana) and specialist open-source models (OmniPaint) on object removal and insertion tasks, while additionally producing editable layers that none of those systems expose in a single forward pass, supporting downstream editing tasks. We plan to release the code, dataset and checkpoints soon.
\end{abstract}
 \section{Introduction}
\label{sec:intro}

\begin{figure}[t!]
  \centering
  \comparisonwithoutfourth{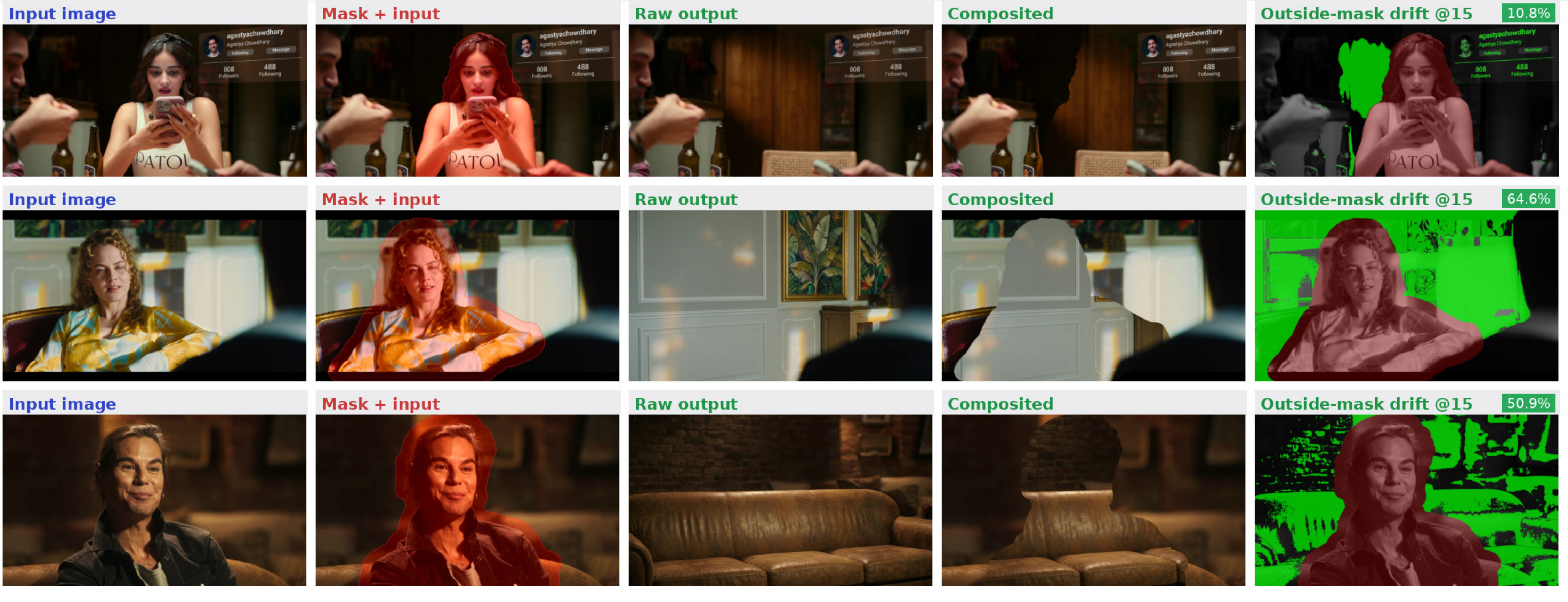}{0.401109}{0.798521}{0.308434}{0}{Nano Banana Pro}{2164}{282}{comparisonnb}
  \par\nointerlineskip\vspace{1pt}
  \noindent\hbox to \linewidth{\cleaders\hbox{\rule{3pt}{0.4pt}\hskip2pt}\hfill\kern0pt}
  \par\nointerlineskip\vspace{2pt}
  \comparisonwithoutfourth{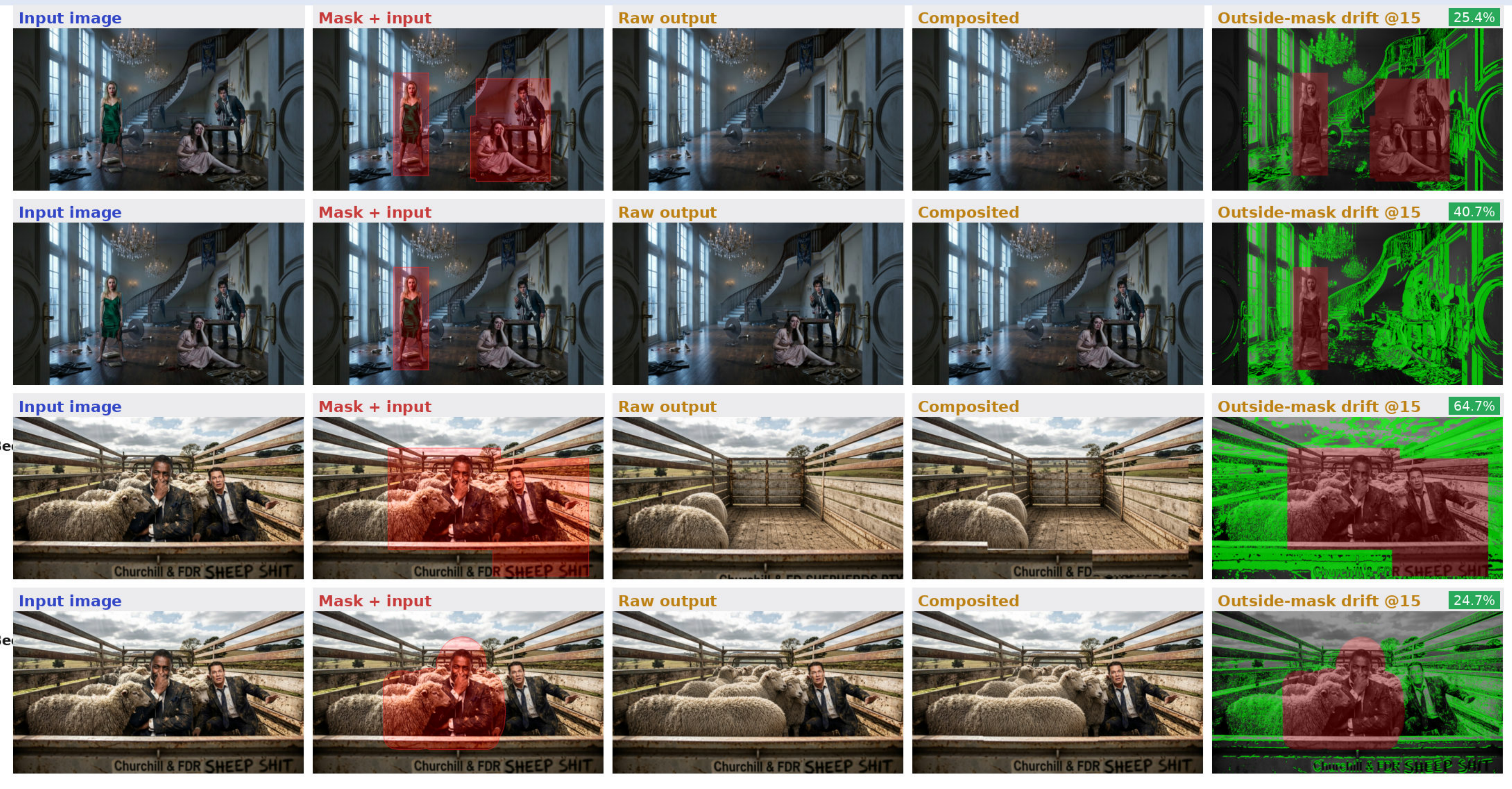}{0.399266}{0.798990}{0.252419}{0.255057}{GPT Image 2}{2179}{280}{comparisongpt}
  \caption{\textbf{Qualitative object-removal results for Nano Banana Pro
  (top) and GPT Image~2 (bottom)}. The examples illustrate residual object traces
  and changes to background content outside the requested edit region.}
  \label{fig:cmp_nb}
  \label{fig:cmp_gpt}
\end{figure}

\begin{figure}[t!]
  \centering
  \includegraphics[width=\linewidth]{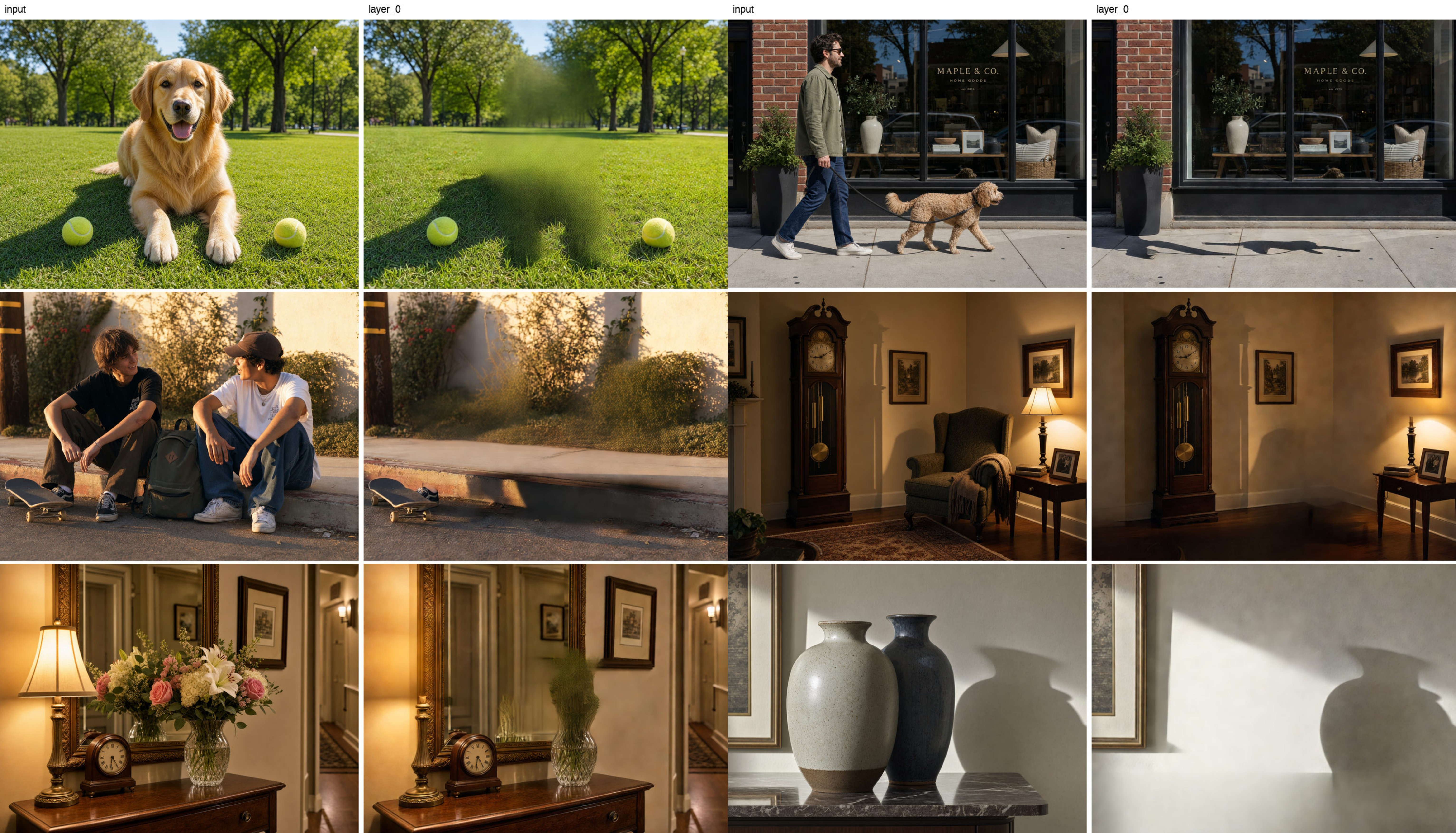}
  \caption{\textbf{Qualitative
layer decomposition results for Qwen-Image-Layered base model}, illustrating residual object
traces in a background decomposition task.}
  \label{fig:cmp_qwen}
\end{figure}

Professional image editing is fundamentally a layered activity. In tools such
as Photoshop, an artist works with a stack of layers and can select a single
object, move it, relight it, or delete it while the rest of the scene remains
pixel-for-pixel intact. Contemporary generative image models, despite their
photorealism, do not expose this structure: they treat an image as a flat,
single-layer composition. As a consequence, editing one element typically
forces a re-generation of the entire frame, and the identity, position, and scale
of untouched content drift in the process.

This flat representation is especially limiting for object removal and
extraction. A real object rarely occupies only its own silhouette; it casts
shadows, produces reflections in glossy surfaces and water, refracts light,
deforms nearby soft materials, and emits light. Existing pipelines built on segmentation or
background removal recover only the object's directly visible pixels. The cast
shadow and the reflection are left stranded in the background, breaking the illusion of a clean separation. Inpainting and mask-based editors such as ObjectClear~\cite{zhao2025objectclear} and OmniPaint~\cite{yu2025omnipaint} partially address removal, however, they do not extract the object layer; they discard it.
This is limiting when creatives or users want to reuse the object or
transfer it across scenes. We instead view our approach as a model capable of transferring objects
from one scene to another, going beyond simple insertion and removal.

We argue that even frontier image-editing models such as GPT-Image-2~\cite{gptimage2} or Nano-Banana Pro~\cite{nanobananapro}
fail to preserve the size and scale of the extracted objects, even though they
perform well on the object-removal task. They also tend to make many
unconstrained edits beyond the object itself. This motivates a stronger case
for image layer decomposition, in which each object is constrained to its own layer.
Because each object is confined to its own layer, the remaining
objects are relatively untouched, vastly reducing the out-of-mask drift that plagues
flat editors. Such a decomposition directly unlocks non-destructive,
text-driven editing and feeds downstream tasks such as relighting, re-insertion,
and compositing.

Rather than train a layered generator from scratch, we build on
Qwen-Image-Layered~\cite{qwenlayered}, a variable-layer latent diffusion model
whose backbone already possesses a strong prior for decomposing an image into
RGBA layers. We adapt this backbone in two ways. First, reusing the model's vision-language encoder,
we enable layer generation from a context image or a mask. Second, we make the decomposition effect-aware by
ensuring that the physical effects associated with the object disappear from
the background.

Our contributions are:
\begin{itemize}
  \item \textbf{Single-pass effect aware amodal extraction.} We extract
        an object and produce a
        clean background with the object and its effect removed in one forward pass, preserving the
        object's original position and scale for downstream editability.  The extraction is amodal: even when the target
object is partially occluded by other elements in the scene, we recover
its complete shape rather than only its visible silhouette.
  \item \textbf{Curated dataset for effect aware image decomposition and object.}
We assemble a large-scale collection of (scene, foreground,
background) layered triplets sourced from existing datasets, and additionally
build our own synthetic 3D dataset of $\sim$114K triplets by procedurally
composing and rendering Blender scenes. The synthetic pipeline gives full
geometric and lighting control, letting us produce clean effect-labelled
decompositions spanning five categories: shadows, reflections, refraction,
deformation, and light sources, including otherwise-hard cases such as
refractive glass, cast reflections in water, and emissive sources.
 \item \textbf{Unified layered editing.} The same model performs both tasks through a unified training paradigm, inserting a reference object into a scene at a specified location by treating insertion as the inverse of extraction.
\end{itemize}


\section{Related Works}
\label{sec:related work}

\paragraph{Layered image generation and decomposition.}
A growing body of work moves generative models beyond flat images toward layered
representations. Qwen-Image-Layered~\cite{qwenlayered} introduces a
variable-layers decomposition MMDiT with a layer-axis rotary encoding
(Layer3D RoPE ~\cite{su2024roformer}) and an RGBA VAE, enabling a variable number of layers to be
generated jointly; it targets primarily
poster-style, inherently editable content. LaDe~\cite{lade} similarly performs
multi-layer generation and decomposition for poster-style imagery.
Lasagna~\cite{lasagna} presents a unified, controllable framework for layered
image generation with visual effects, supporting text-to-layer generation and
foreground-plus-background conditioned photorealistic synthesis.
Our method extends beyond just conditioned layer generation to address unified effect-aware layer decomposition and editing.

\paragraph{Object removal and effect handling.}
Mask-conditioned removal and inpainting methods, including recent
diffusion-based erasers such as
ObjectClear~\cite{zhao2025objectclear}, produce a background with the object removed but
do not return the object as a reusable layer. PICABench~\cite{pu2025picabench}
proposes a physics-aware image-editing benchmark as well as a dataset for realistic image editing. ROSE~\cite{rose} is another such line of work that removes objects from videos along with their side effects.
Compared to these, we treat removal as a by-product of a
complete, editable decomposition rather than as the end goal. 

\paragraph{Object insertion and unified editing.}
Generative compositing methods insert a reference object into a target scene.
ObjectStitch~\cite{song2023objectstitch} uses a diffusion model to composite an
object into a background and harmonize its appearance, and
AnyDoor~\cite{chen2024anydoor} teleports a target object into a user-specified
location in a zero-shot, identity-preserving manner using detail features
learned from video frames. 
A parallel line of
work also explores unified editing: EffectErase~\cite{effecterase} jointly
removes and re-inserts objects to achieve high-quality effect erasing.
We approach unified editing from a layered perspective, enabling us to reuse RGBA layers across scenes.

\section{Methodology}
\label{sec:method}
\begin{figure*}[t]
  \centering
  \includegraphics[width=\linewidth]{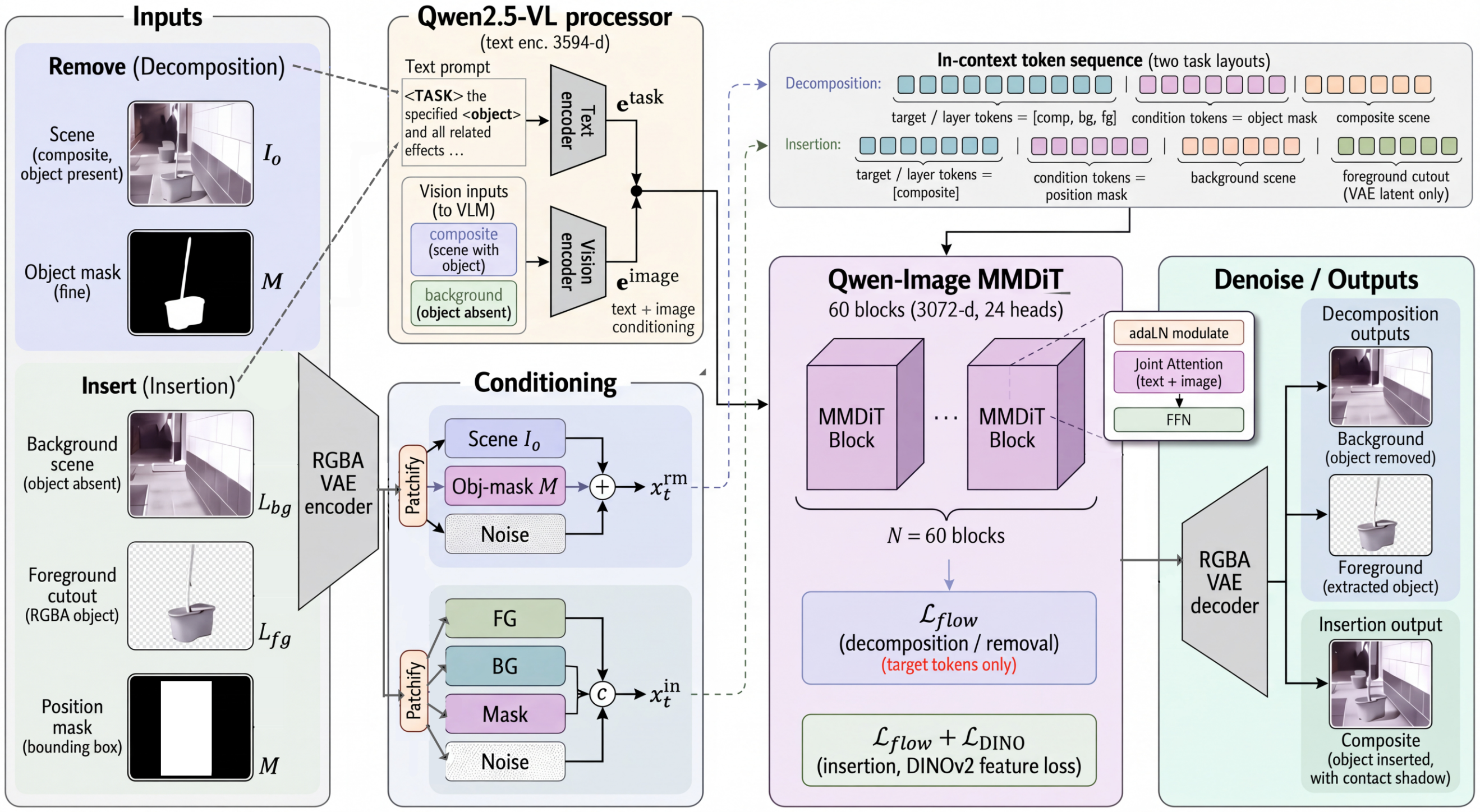}
  \caption{\textbf{Model architecture.} The input images and referring mask are encoded by a shared RGBA VAE and
concatenated along the sequence dimension, so a single attention operation
jointly produces every output layer, each confined to its own position on
the learned layer axis. The same architecture supports both directions of
the task: for \textbf{decomposition}, a full scene together with a referring
mask is decoded into a foreground layer (the referred object) and a clean background layer; for \textbf{insertion}, a
background layer, a foreground object, and a position mask are decoded into
a single composited scene layer. Layer-axis positions select which
direction to run without changing the backbone or the weights. The inset
(lower right) summarizes the training objective: a flow-matching loss
$\mathcal{L}_{\mathrm{flow}}$ for decomposition, and
$\mathcal{L}_{\mathrm{flow}}$ plus a DINOv2~\cite{oquab2023dinov2} identity loss
$\mathcal{L}_{\mathrm{DINO}}$ on the inserted object for insertion.}
  \label{fig:arch}
\end{figure*}

We build on Qwen-Image-Layered~\cite{qwenlayered}, a latent diffusion model that
generates a variable number of RGBA layers jointly with the composite image: a
shared RGBA VAE encodes the image and target layers, and a dedicated layer axis
gives each layer an addressable position and a variable count. We keep the
Qwen2.5-VL \cite{bai2025qwen3} text encoder and the RGBA VAE frozen and finetune only the diffusion
transformer (DiT)~\cite{Peebles_2023_ICCV}, redirecting its strong
layer-decomposition prior toward two
paired problems on photorealistic scenes: effect-complete decomposition of a
scene into (foreground, background) layers, and its inverse, mask-conditioned
insertion of an object into a background. At each denoising step, task inputs
are supplied as conditioning channels alongside each noised output-layer latent.

\paragraph{Conditioning.}
Each RGBA input is encoded by the RGBA VAE as a $16$-channel latent at
$1/8$ spatial resolution, and each mask is aligned to the same latent grid.
For every output layer $\ell$, we concatenate its noised latent $z_t^\ell$
channel-wise with the task conditioning: the scene latent and referring mask
for decomposition, or the background latent, object latent, and position mask
for insertion. We then split this combined tensor into non-overlapping
$2\times2$ patches and flatten each patch. A single $16$-channel latent
contributes $16\cdot2\cdot2=64$ values to a patch. After the conditioning
channels are appended, a learned linear layer maps the full patch vector
to the MM-DiT hidden width $d$. The scene/background is also passed to the
multimodal Qwen2.5-VL text encoder as an image prompt for semantic conditioning.

An $H\times W$ output therefore produces
$N=\tfrac{H}{16}\tfrac{W}{16}$ projected spatial tokens for each output layer.
So one layer can be represented as a sequence $X_\ell\in\mathbb{R}^{N\times d}$. For $L$ predicted layers, the image sequence is
$X=[X_1;\ldots;X_L]$.  

\paragraph{Joint attention.}
Token positions use Layer3D RoPE~\cite{qwenlayered}, a factorised three-axis
rotary embedding over (layer/depth, height, width). The text tokens from the multimodal text encoder are concatenated
with the full image-token sequence, and the two streams attend jointly
in every MM-DiT block, each with its own adaptive modulation.

\paragraph{RGBA decoding.}
After the final block the denoised target tokens are un-patchified back to $L$
latent planes and decoded by a $4$-channel RGBA VAE decoder, so every
emitted layer carries its own alpha channel.

\subsection{Task formulation}
We formulate two paired tasks on a shared backbone.
\paragraph{Decomposition.} Given an input image $I$ and a referring mask
$M$, we seek a foreground RGBA layer $L_{\mathrm{fg}}$ containing the
referred object, and a
background layer $L_{\mathrm{bg}}$ in which the object effects have been
removed. The pair $(L_{\mathrm{fg}}, L_{\mathrm{bg}})$ is directly consumable by downstream relighting, editing, and
re-insertion. Object-and-effect causation is learned from the
effect-labelled data of \cref{sec:data}, which pairs each scene with its
clean background under matched lighting.

\paragraph{Insertion.} Given a background image $B$, a foreground object
$F$, and a position mask $M_p$, we produce a composited scene layer
$L_{\mathrm{scene}}$ in which $F$ has been placed at the region specified
by $M_p$ with plausible shadows, reflections, and other effects rendered
into the surrounding background. Insertion is the inverse of the
decomposition task above and reuses the same backbone with a different
layer-axis assignment.


\subsection{Training details}
Both tasks are trained with the backbone's native flow-matching objective
$\mathcal{L}_{\mathrm{flow}}$, applied to the foreground/background latents
for decomposition and to the composited-scene latent for insertion. For
insertion we add a DINOv2 identity term $\mathcal{L}_{\mathrm{DINO}}$ on the
inserted-object region, which anchors the object's appearance while the flow
loss renders the surrounding shadows, reflections, and lighting; the two
objectives are thus $\mathcal{L}_{\mathrm{flow}}$ (decomposition) and
$\mathcal{L}_{\mathrm{flow}}+\lambda\,\mathcal{L}_{\mathrm{DINO}}$ (insertion),
as illustrated in \cref{fig:arch}. We train a single set of weights on both
tasks simultaneously, every mini-batch mixes decomposition and insertion
examples. Full training
hyperparameters are given in \cref{sec:appendix_method}.

\section{Data}
\label{sec:data}

Paired layered supervision: an image together with its object foreground layer
and a clean background, does not exist at scale, so we curate it cheaply from
synthetic and real sources. Our primary source is a synthetic Blender
dataset. 

\begin{figure*}[t]
  \centering
  \includegraphics[width=\linewidth]{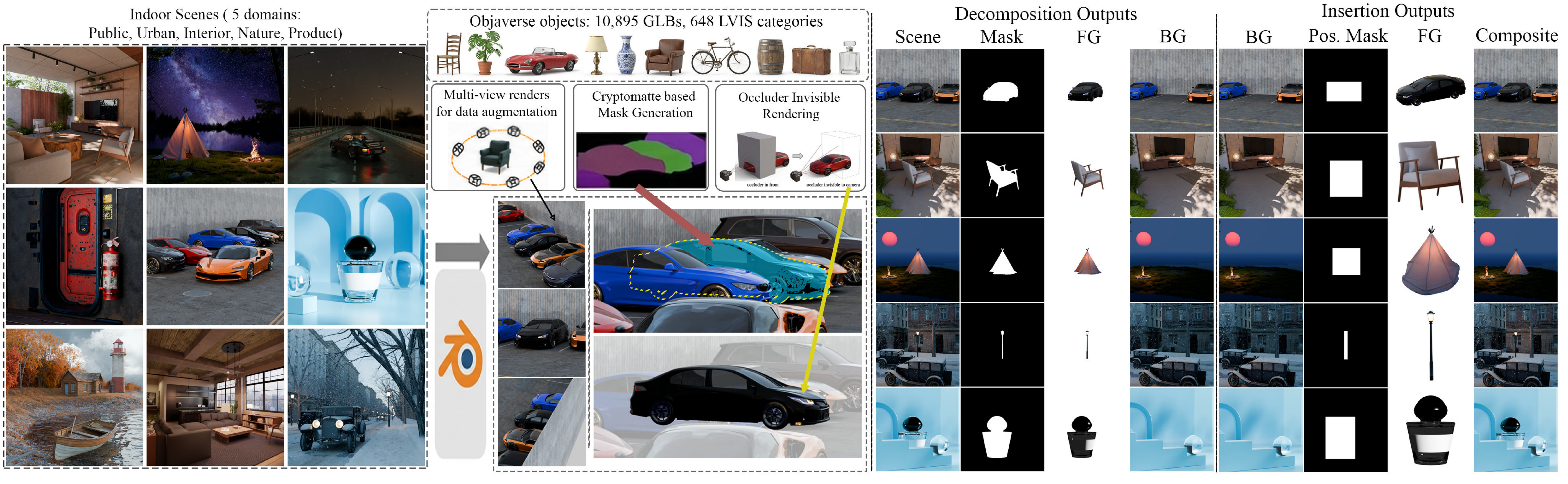}
  \caption{\textbf{Synthetic layered-data pipeline.} We assemble  3D scenes and optionally populate them with Objaverse~\cite{deitke2023objaverse} assets. Each scene is captured from several orbit cameras; object masks are created directly from the renderer's Cryptomatte object-ID pass; and each foreground is produced by occluder-invisible rendering, where occluders are made invisible to camera rays, so the target renders whole, and the same pass yields an object-removed background.
}
  \label{fig:datapipe}
\end{figure*}

\paragraph{Synthetic data.}
Each sample, as illustrated in \cref{fig:datapipe}, starts from a
hand-assembled, license-free 3D environment (indoor rooms, nature, and public
exteriors). To diversify the objects, and to supply
targets for largely empty scenes, we optionally
add an object, either by duplicating and relocating an object already
in the scene, borrowing one from a donor scene, or importing an
Objaverse~\cite{deitke2023objaverse} asset, placed at a validated,
collision-free, in-frame location. A camera is then orbited around the target's
area-weighted centre to produce several viewpoints (varied yaw, pitch, and
distance), each re-lit under a small set of lighting conditions, so the same
object is observed from many angles. For every (target, viewpoint, condition) we render the
same scene three ways. One is the the full \textbf{scene}. Second is the
\textbf{background}, re-rendered with the target's meshes hidden and its shadow/reflection/transmission ray contributions disabled,
so its light-carried effects vanish. Last is the \textbf{foreground}, obtained by a
ray-visibility technique in which every object other than the target is made
invisible to camera rays only. The target therefore renders
whole, including the parts occluded in the full scene, creating an amodal foreground layer. Per-target Cryptomatte object identities provide exact visible-coverage masks for the objects as part of the training data, and visibility/occlusion gates
drop targets that are too small, fully sealed inside other geometry, or not
actually visible in the scene.
This yields $\sim$32K decomposition triplets,
expanded to $\sim$114K insertion pairs by a multi-view cross-perspective stage.

We further populate the dataset with real sources: DESOBA~v1/v2~\cite{desobav2} (object$+$shadow
masks) and PICA-100k physics-effect (before, after) pairs. Dataset construction details are in
\cref{sec:appendix_data}.

 
\section{Experiments}
\label{sec:experiments}

\subsection{Experimental Procedure}
We evaluate our unified model on both object removal and object
insertion, and report two benchmarks in the main paper. ObjMove-A
comprises $200$ real two-shot sets from the ObjectMover benchmark~\cite{yu2025objectmover}: each set pairs a real clean-background
shot with a real target shot of the placed object, so both directions are scored against real
photographs. We also prepare a curated held-out test set created from PICABench, seperate from the PICA-100k dataset, and the synthetic Blender dataset. It contains $200$ hand-curated
samples ($40$ per effect category: shadow, reflection, refraction, lighting,
and deformation) with ground-truth foreground and background layers, used to
probe effect-aware removal and insertion. The standard object-removal
benchmarks OBER-Test, OBER-Wild, and RORD-Val-343~\cite{sagong2022rord}
are reported in the appendix (\cref{tab:ober,tab:oberwild,tab:rord}). For
removal we compare our model against GPT Image 2, Nano Banana Pro, OmniPaint~\cite{yu2025omnipaint},
the inpainting baselines LaMa~\cite{suvorov2022lama}, MAT~\cite{li2022mat},
and PowerPaint~\cite{zhuang2024powerpaint}, plus the specialist ObjectMover;
for insertion against AnyDoor~\cite{chen2024anydoor},
ObjectStitch~\cite{song2023objectstitch}, OmniPaint, and
ObjectMover.

\paragraph{Metrics.}
For removal we measure reconstruction fidelity with PSNR and SSIM, perceptual similarity with LPIPS~\cite{lpips}, and
background realism with FID~\cite{heusel2017fid}; we additionally report
ReMOVE~\cite{chandrasekar2024remove}, a reference-free score for object-removal
quality. For insertion we report object-fidelity against the
reference object (CLIP-I~\cite{clip}, DINOv2~\cite{oquab2023dinov2}, CUTE ~\cite{kotar2023these}, and
DreamSim~\cite{fu2023dreamsim}) and no-reference image quality
(MUSIQ~\cite{ke2021musiq}, MANIQA~\cite{yang2022maniqa}), alongside whole-scene
full-reference metrics.


\subsection{Quantitative Results}

\paragraph{Object removal.} 
On ObjMove-A, Our model remains consistent and competitive across different metrics: PSNR, LPIPS, SSIM and FID; the leading systems sit in a narrow
reference-free ReMOVE band ($0.87$--$0.88$). The classical inpainting models
(PowerPaint, LaMa, MAT, SD-Inpaint) fall well behind on the full-reference
metrics, although LaMa's blurry fills inflate its SSIM. The held-out set preserves this ordering:
Our model is best on PSNR, SSIM, and ReMOVE and ties
OmniPaint on LPIPS and FID, while outranking the commercial models GPT Image~2, Nano Banana) across the
full-reference metrics.


\begin{table}[t]
  \centering
  \resizebox{\linewidth}{!}{%
  \begin{tabular}{lccccc}
    \toprule
    System & PSNR$\uparrow$ & SSIM$\uparrow$ & LPIPS$\downarrow$ & FID$\downarrow$ & ReMOVE$\uparrow$ \\
    \midrule
    \textbf{Ours}              & \textbf{30.32} & \dashuline{0.912} & \dashuline{0.071} & 21.76 & 0.873 \\
    OmniPaint                  & \dashuline{29.83} & \dashuline{0.912} & \textbf{0.055} & \textbf{12.40} & 0.870 \\
    ObjectMover                & 27.50 & 0.823 & 0.183 & 24.36 & \textbf{0.881} \\
    GPT Image~2                & 28.10 & 0.867 & 0.077 & 22.27 & \dashuline{0.880} \\
    Nano Banana                & 29.05 & 0.859 & 0.077 & \dashuline{18.79} & 0.837 \\
    PowerPaint v2-1            & 23.70 & 0.837 & 0.123 & 51.76 & 0.590 \\
    LaMa                       & 23.22 & \textbf{0.934} & 0.075 & 49.46 & 0.490 \\
    MAT                        & 23.01 & 0.906 & 0.152 & 48.78 & 0.447 \\
    SD-Inpaint (SD1.5)         & 22.76 & 0.775 & 0.189 & 56.23 & 0.553 \\
    \bottomrule
  \end{tabular}}
  \caption{Object removal on \textbf{ObjMove-A} (real two-shot
  sets from the ObjectMover benchmark). Best in \textbf{bold}, second best
  \dashuline{dashed-underlined}.}
  \label{tab:objmove_removal}
\end{table}

\paragraph{Object insertion.}
We evaluate insertion on ObjMove-A and the curated held-out set under two
complementary views. The whole-scene view is a full-reference comparison against
the target image; it rewards edits that place the
object and its effects while leaving the rest of the scene intact. The
object-fidelity view instead crops the inserted region and compares it to the
reference object.

On ObjMove-A (\cref{tab:objmove_insertion_merged}) for the cropped object, the open baselines trade the lead across individual identity
metrics and our model stays within this band, since the crop isolates a sharp
paste of the reference object and ignores its surroundings. On the whole scene, our model is clearly strongest across the full-reference metrics,
while the closed-source editors collapse because they re-render the frame and
drift the untouched background even when their pasted object looks faithful.

\begin{table*}[t]
  \centering
  \small
  \begin{tabular}{l cccc : cccccc}
    \toprule
    & \multicolumn{4}{c:}{Whole-scene full-reference} & \multicolumn{6}{c}{Object-fidelity (cropped object)} \\
    \cmidrule(lr){2-5}\cmidrule(lr){6-11}
    System & PSNR$\uparrow$ & SSIM$\uparrow$ & LPIPS$\downarrow$ & FID$\downarrow$
    & CLIP-I$\uparrow$ & DINOv2$\uparrow$ & CUTE\textsuperscript{*}$\uparrow$ & DreamSim$\uparrow$ & MUSIQ$\uparrow$ & MANIQA$\uparrow$ \\
    \midrule
    \textbf{Ours}   & \textbf{25.52} & \textbf{0.907} & \textbf{0.088} & 37.35 & 0.811 & 0.505 & 0.609 & 0.668 & 67.32 & 0.370 \\
    ObjectMover     & \dashuline{24.22} & 0.809 & 0.199 & \textbf{36.28} & \dashuline{0.835} & \dashuline{0.537} & 0.606 & \textbf{0.727} & 48.80 & 0.269 \\
    AnyDoor         & 24.11 & \dashuline{0.888} & \dashuline{0.091} & 41.83 & 0.829 & \textbf{0.582} & \textbf{0.651} & \dashuline{0.690} & 64.33 & 0.363 \\
    ObjectStitch    & 23.02 & 0.787 & 0.208 & 52.25 & 0.787 & 0.347 & 0.475 & 0.559 & 52.03 & 0.275 \\
    OmniPaint       & 22.93 & 0.875 & 0.103 & \dashuline{36.69} & \textbf{0.838} & \dashuline{0.537} & \dashuline{0.611} & 0.682 & \dashuline{68.19} & \textbf{0.390} \\
    GPT Image~2     & 17.89 & 0.643 & 0.250 & 54.84 & 0.805 & 0.507 & 0.534 & 0.589 & \textbf{69.75} & \dashuline{0.384} \\
    Nano Banana     & 20.31 & 0.814 & 0.147 & 58.95 & 0.781 & 0.421 & 0.453 & 0.510 & 67.26 & 0.380 \\
    \bottomrule
  \end{tabular}
  \caption{\textbf{Object insertion on ObjMove-A}. Left: whole-scene
  full-reference comparison against the real target shot. Right: object-fidelity on the inserted-object
  crop vs.\ the reference cutout. Best in \textbf{bold}, second best
  \dashuline{dashed-underlined}}
  \label{tab:objmove_insertion_merged}
\end{table*}

On the held-out set, the closed-source editors GPT Image~2 and Nano Banana lead
the object-identity metrics, yet our model is the strongest open baseline on every one of them,
keeping it competitive with the closed-source editors on the object itself. On
full-scene recomposition (\cref{tab:curated_insref_whole}), however, our model
wins every whole-scene metric by a clear margin, because it inserts both the
object and its induced physical effect without disturbing the surrounding scene,
whereas the closed-source editors and open baselines either drop the effect or
alter the background outside the crop. In short, our model matches the
closed-source models on object fidelity and is markedly better on overall scene
composition.

\begin{table*}[t]
  \centering
  \resizebox{\linewidth}{!}{%
  \begin{tabular}{l ccccc : l cccccc}
    \toprule
    \multicolumn{6}{c:}{Removal} & \multicolumn{7}{c}{Insertion (object-fidelity)} \\
    \cmidrule(lr){1-6}\cmidrule(lr){7-13}
    System & PSNR$\uparrow$ & SSIM$\uparrow$ & LPIPS$\downarrow$ & FID$\downarrow$ & ReMOVE$\uparrow$
    & System & CLIP-I$\uparrow$ & DINOv2$\uparrow$ & CUTE\textsuperscript{*}$\uparrow$ & DreamSim$\uparrow$ & MUSIQ$\uparrow$ & MANIQA$\uparrow$ \\
    \midrule
    \textbf{Ours} & \textbf{24.93} & \textbf{0.787} & \dashuline{0.205} & \dashuline{66.63} & \textbf{0.769}
      & \textbf{Ours} & 0.823 & 0.431 & 0.460 & \dashuline{0.524} & 63.34 & 0.367 \\
    OmniPaint & \dashuline{22.50} & 0.761 & \textbf{0.198} & \textbf{66.18} & 0.759
      & AnyDoor & 0.815 & 0.420 & 0.431 & 0.487 & 54.48 & 0.351 \\
    LaMa & 20.44 & 0.758 & 0.210 & 112.76 & 0.693
      & OmniPaint & 0.787 & 0.352 & 0.407 & 0.480 & \textbf{67.58} & \textbf{0.410} \\
    MAT & 20.05 & \dashuline{0.763} & 0.273 & 118.23 & 0.663
      & ObjectStitch & 0.793 & 0.255 & 0.315 & 0.395 & 51.18 & 0.287 \\
    GPT Image~2 & 20.58 & 0.674 & 0.249 & 76.91 & \dashuline{0.765}
      & GPT Image~2 & \textbf{0.832} & \textbf{0.552} & \textbf{0.571} & \textbf{0.563} & \dashuline{66.77} & \dashuline{0.391} \\
    Nano Banana & 20.11 & 0.674 & 0.244 & 92.17 & 0.712
      & Nano Banana & \dashuline{0.828} & \dashuline{0.542} & \dashuline{0.561} & \textbf{0.563} & 61.82 & 0.353 \\
    \bottomrule
  \end{tabular}}
  \caption{\textbf{Evaluations on held-out set}. Left: object
  removal. Right:
  object insertion, object-fidelity. Best in \textbf{bold}, second best
  \dashuline{dashed-underlined}}
  \label{tab:curated_merged}
  
\end{table*}
\begin{table*}[t]
  \centering
  \small
  \begin{tabular}{lcccc}
    \toprule
    System & PSNR$\uparrow$ & SSIM$\uparrow$ & LPIPS$\downarrow$ & FID$\downarrow$ \\
    \midrule
    \textbf{Ours}   & \textbf{21.20} & \textbf{0.777} & \textbf{0.220} & \textbf{77.49} \\
    AnyDoor         & 18.67 & 0.714 & 0.282 & 89.48 \\
    OmniPaint       & \dashuline{18.68} & \dashuline{0.730} & \dashuline{0.245} & 91.48 \\
    ObjectStitch    & 18.15 & 0.673 & 0.325 & 111.31 \\
    GPT Image~2     & 16.88 & 0.586 & 0.315 & 91.41 \\
    Nano Banana     & 18.31 & 0.664 & 0.259 & \dashuline{86.85} \\
    \bottomrule
  \end{tabular}
  \caption{\textbf{Whole-scene insertion on the held-out set}: full-reference metrics vs.\ the ground-truth recomposition. Best in \textbf{bold},
  second best \dashuline{dashed-underlined}.}
  \label{tab:curated_insref_whole}

  \vspace{3pt}
  \resizebox{\linewidth}{!}{%
  \begin{tabular}{l ccccc : l ccccc}
    \toprule
    \multicolumn{6}{c:}{Removal --- Effect / Realism ($\uparrow$)} & \multicolumn{6}{c}{Insertion --- Effect / Realism ($\uparrow$)} \\
    \cmidrule(lr){1-6}\cmidrule(lr){7-12}
    System & Opus 5.5 & GPT-5.6 & Llama4-Mav & Grok-4.6 & Cons.
    & System & Opus 5.5 & GPT-5.6 & Llama4-Mav & Grok-4.6 & Cons. \\
    \midrule
    \textbf{Ours} & \textbf{3.50} / 3.67 & \textbf{3.32} / 3.78 & 3.92 / 4.01 & \textbf{3.23} / 3.77 & \textbf{3.49} / 3.81
      & \textbf{Ours} & \textbf{2.10} / 2.45 & \textbf{2.59} / \textbf{3.01} & \textbf{4.08} / \textbf{4.08} & 2.00 / 2.54 & \textbf{2.68} / \textbf{3.02} \\
    OmniPaint & 3.13 / 3.63 & 3.06 / 3.88 & \textbf{4.05} / \textbf{4.09} & 2.98 / 3.94 & 3.30 / 3.88
      & AnyDoor & 1.81 / 2.23 & 2.16 / 2.43 & 4.00 / 3.96 & 1.96 / 2.46 & 2.48 / 2.77 \\
    LaMa & 1.36 / 1.91 & 1.44 / 2.33 & 3.96 / 3.98 & 1.75 / 2.95 & 2.13 / 2.79
      & OmniPaint & 1.95 / 2.33 & 2.08 / 2.42 & 4.00 / 3.96 & 1.92 / 2.47 & 2.49 / 2.79 \\
    MAT & 1.34 / 1.73 & 1.43 / 2.24 & 3.90 / 3.94 & 1.65 / 2.53 & 2.08 / 2.61
      & ObjectStitch & 1.37 / 1.70 & 1.48 / 1.74 & 3.94 / 3.88 & 1.43 / 1.85 & 2.06 / 2.29 \\
    GPT Image~2 & 3.25 / \textbf{4.05} & 3.06 / \textbf{4.20} & 3.87 / 3.96 & 3.11 / \textbf{4.22} & 3.32 / \textbf{4.11}
      & GPT Image~2 & 2.06 / \textbf{2.77} & 2.29 / 2.69 & 3.97 / 3.97 & 1.97 / \textbf{2.63} & 2.57 / 3.01 \\
    Nano Banana & 2.37 / 3.46 & 2.46 / 4.00 & 3.96 / 4.01 & 2.54 / 4.19 & 2.83 / 3.92
      & Nano Banana & 2.04 / 2.59 & 2.31 / 2.58 & 4.04 / 4.04 & \textbf{2.04} / 2.50 & 2.62 / 2.93 \\
    \bottomrule
  \end{tabular}}
  \caption{\textbf{Curated multi-judge rubric} . Mean
  effect\,/\,realism ($1$--$5$) from each of the four VLM judges and their
  consensus, for removal (left) and insertion (right). The best effect and
  realism scores for each judge are in \textbf{bold}.}
  \label{tab:vlm_rubric}
\end{table*}

\begin{figure*}[t]
  \centering
  \includegraphics[width=\linewidth]{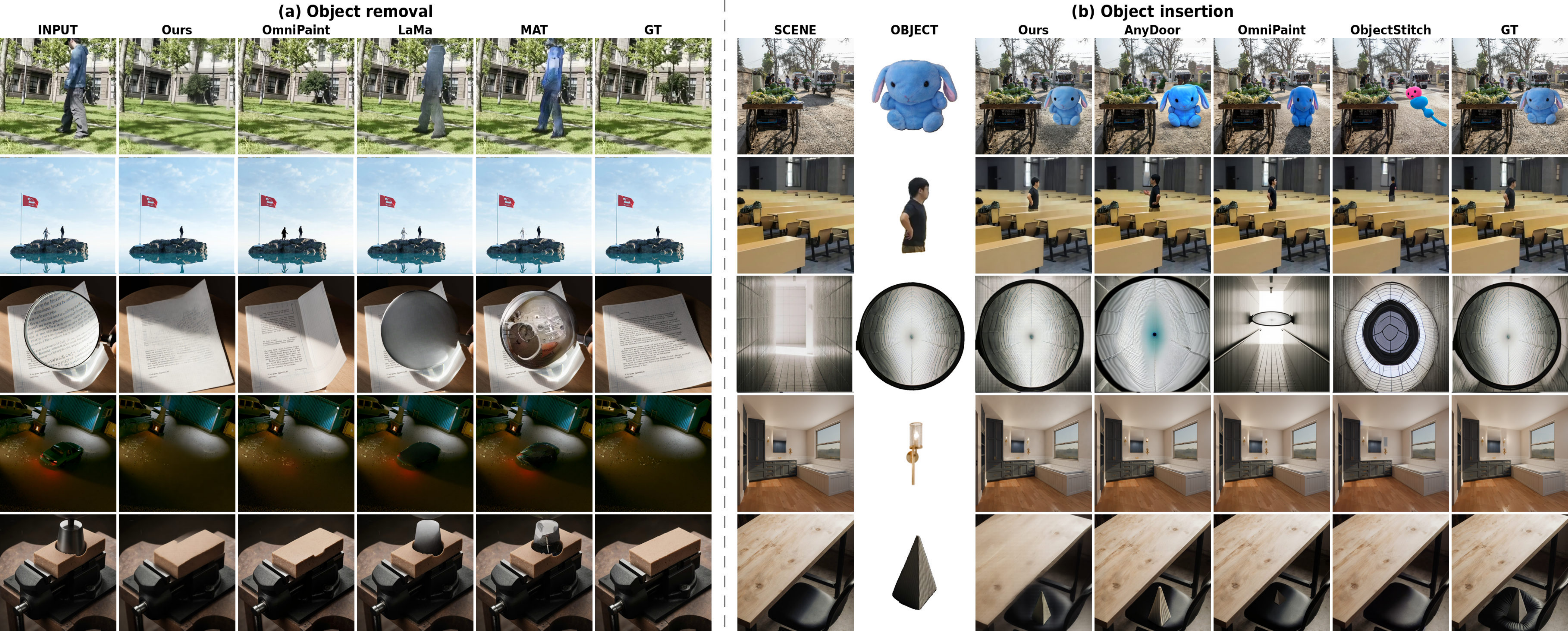}
  \caption{\textbf{Qualitative results on the held-out test set}, one row per
  effect: shadow, reflection, refraction, lighting, and deformation.
  \textbf{(a) Object removal}. \textbf{(b) Object insertion}. Our unified model
  removes or inserts each object together with the corresponding physical effect.}
  \label{fig:holdout_qual}
\end{figure*}

\subsection{Effect-Aware Evaluation with a VLM Judge}
\label{sec:vlm}
The reference metrics do not isolate
how faithfully a system reproduces the physical effect an object induces
. To probe this directly we score the outputs on the hold-out set with a panel of four
vision--language judges: Claude Opus~5.5~\cite{anthropic2026opus55},
GPT-5.6 Sol~\cite{openai2026gpt56}, Llama~4 Maverick~\cite{meta2025llama4},
and Grok~4.6~\cite{xai2026grok46}, reporting their consensus alongside inter-judge agreement in the appendix. Each output is scored on how well it removes the effects and replicates realism on a $1$--$5$ scale, judging the output
against the ground truth); the full
protocol and the exact prompt templates are given in \cref{sec:vlm_prompts}.

\paragraph{Rubric scores.}
Under (\cref{tab:vlm_rubric}), Our model earns the highest consensus
effect score on both tasks,  ahead of every baseline, including the closed-source models
(GPT Image~2, Nano Banana) and OmniPaint; the classical inpaintining models collapse on removal effect, since erasing only the object's pixels leaves its shadow or reflection behind. This ordering is consistent across the Opus, GPT, and Grok judges, whereas Llama4-Maverick assigns almost every system
$\sim$$4.0$ and barely discriminates, so we treat it as the weakest judge of the
four. GPT Image~2 attains the
top realism score on removal by producing a clean, plausible frame, while our model leads on effect and also tops the
insertion realism consensus.

\begin{figure*}[t]
  \centering
  \includegraphics[width=\linewidth]{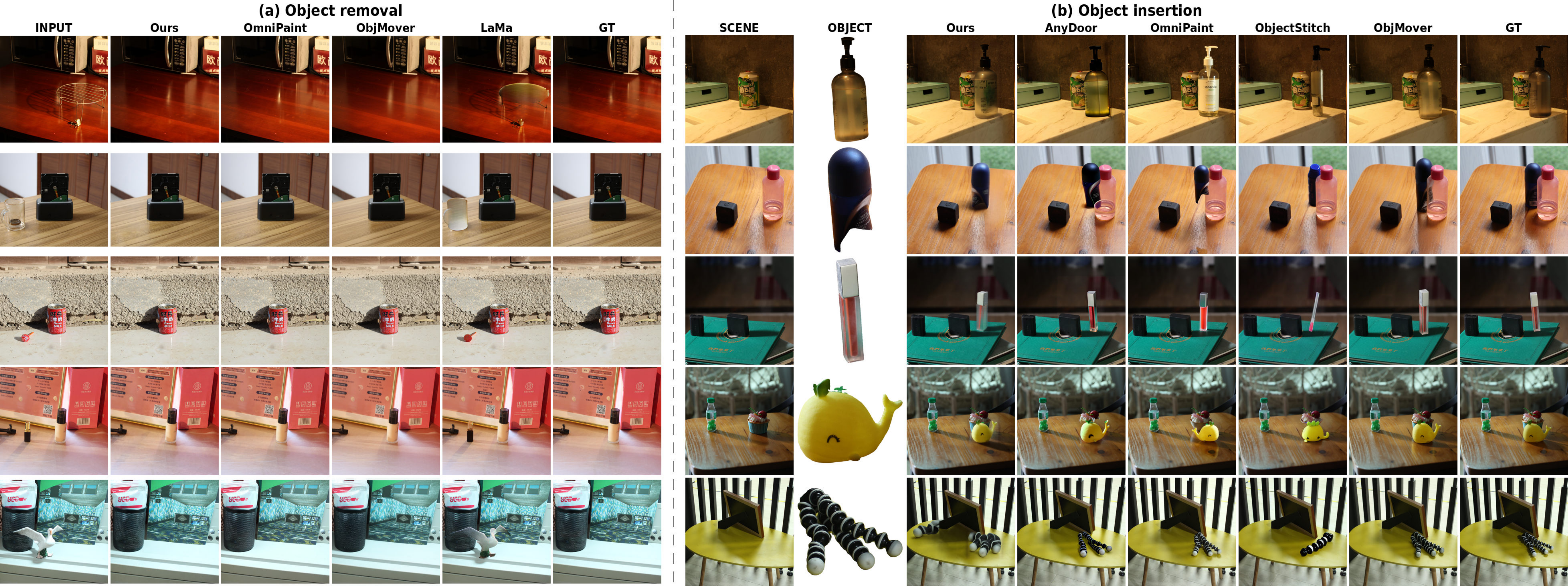}
  \caption{\textbf{Qualitative results on \textsc{ObjMove-A}.}
  \textbf{(a) Object removal}. \textbf{(b) Object insertion}. On real scenes,
  our model removes objects with their shadows and inserts them with plausible
  scale, perspective, and contact shadows.}
  \label{fig:objmove_qual}
\end{figure*}

\subsection{Qualitative Results}

\Cref{fig:holdout_qual} shows our unified model on the curated held-out set, one
row per effect category: on removal (a) it erases the object together with its
cast shadow, reflection, refraction, lighting change, or contact deformation,
and on insertion (b) it re-introduces the matching effect for the placed object.
\Cref{fig:objmove_qual} shows the same two tasks on the real two-shot ObjMove-A
benchmark, where our model removes objects with their shadows and inserts them
with plausible scale, perspective, and contact shadow. Extended evaluations and further galleries are provided in the appendix.

\subsection{Background Drift}
\label{sec:drift}

An edit should leave the rest of the image untouched, so we measure how much each model changes regions it was not asked to edit. The reference is the image the user provided (the
input for removal, the empty scene for insertion). We align every output to the
reference frame, resize to a short side of $512$, and compute the per-pixel
drift $|\hat{I}-I_{\mathrm{ref}}|$, averaged over RGB values.


However, considering all pixels outside the mask would penalize correct behaviour, since a model should change pixels outside the object mask when it erases or casts a shadow. We therefore average drift over a static
region: pixels outside the mask where the input and the ground truth agree. This excludes legitimate effect edits and keeps
only pixels whose correct value is the input itself.


We apply the same measure to the ground truth itself. Even an ideal edit does not reach $0$ mean static drift, so the absolute numbers
should be read comparatively rather than as pure error.  There are a few reasons.
\emph{(i)} On the
synthetic slice the background layer is a path-traced
re-render, so Monte-Carlo sampling noise and denoiser variation differ
pixel-by-pixel from the full-scene render even where the geometry is untouched;
on the real benchmarks the reference is a second photograph, carrying small
exposure, white-balance, and camera-motion differences. \emph{(ii)} Removing or
inserting an object perturbs indirect illumination across the whole
scene, like bounce light, ambient occlusion, and colour bleed, so faint but
physically-correct lighting changes extend beyond the object and its masked
effect. \emph{(iii)} The effect-exclusion mask is a hard binary region, so soft
tails of the effect (shadow penumbra, faint reflections) just outside it still
register as drift. \emph{(iv)} AgX tone-mapping and $8$-bit quantisation add a
small per-pixel baseline. The floor is therefore the practial minimum drift. and  the meaningful quantity is drift above it.


\begin{table}[t]
  \centering
  \small
  \begin{tabular}{lcc}
    \toprule
    System & Removal & Insertion \\
    \midrule
    \textbf{Ours}                & \textbf{2.60} & \textbf{2.30} \\
    AnyDoor                      & --   & 3.12 \\
    OmniPaint                    & 6.03 & 4.68 \\
    ObjectStitch                 & --   & 5.22 \\
    PowerPaint v2-1              & 8.98 & -- \\
    SD-Inpaint (SD1.5)           & 6.63 & -- \\
    GPT-Image-2                  & 8.08 & 12.77 \\
    Nano-Banana                  & 6.57 & 6.05 \\
    LaMa\textsuperscript{$\dagger$} & 2.19 & -- \\
    \bottomrule
  \end{tabular}
  \caption{\textbf{Background drift} on the hold out test set,lower is better; Best full-frame system in
  \textbf{bold}.}
  \label{tab:drift}
\end{table}

\paragraph{Results.}
\Cref{tab:drift} reports static-region drift on the hold out set. Entries marked empty are insertion only / removal only models. Among systems that regenerate the full frame, Our model drifts
the least on both tasks, versus OmniPaint, ObjectStitch ,the SD/PowerPaint inpainters, and the commercial image
editors GPT-Image-2 and Nano-Banana, all of which regenerate the full frame and drift $3$--$6\times$
more, with GPT-Image-2 the worst by a wide margin on insertion.   LaMa pastes the unmasked input back, so 
their near-floor removal drift holds by construction, however they perform poorly on the actual removal task itself. Per-pixel drift maps for
representative samples are shown in the
appendix.

\FloatBarrier
\section{Conclusion}
\vspace{-0.2cm}
\label{sec:conclusion}

We present a dataset and a unified framework for effect-aware image layered
decomposition: from a single scene and a referring mask, our model produces
a foreground layer that carries the object, and a clean background, producing re-usable layers. These layers can be used in downstream editing tasks like re-insertion and composition. We see this
as a step toward layered generative models that support the layered, non-destructive
workflows creative tools have relied on for decades: by localizing elements to their own layers, we unlock detail-preserving editing.

\section{Limitations}
Our model currently handles a single object and its associated effects per pass, without supporting simultaneous decomposition or composition of multiple objects. Layer fidelity and background preservation across multi-turn edits remain untested. Additionally, the model is trained on photorealistic scenes, and its generalization to other visual styles remains beyond scope.

\section{LLM Usage Declaration}
Large language and vision-language models (LLMs/VLMs) are used in this work as components of our method and evaluation. Our data pipeline and
protocols build on pre-trained models, namely Qwen3-VL~\cite{qwen3vl} for image
captioning and open-vocabulary object grounding, Grounded-SAM~2~\cite{groundedsam,sam2}
for segmentation, and a panel of vision-language judges (Claude Opus~5.5~\cite{anthropic2026opus55},
GPT-5.6 Sol~\cite{openai2026gpt56}, Llama~4 Maverick~\cite{meta2025llama4},
and Grok~4.6~\cite{xai2026grok46}) for evaluation; the
synthetic Blender dataset was additionally assembled by Claude Fable 5.1 driving a
headless renderer, with human supervison.  The authors used Claude Code
for copy-editing, phrasing, and \LaTeX{} formatting of the manuscript. All
research ideas, technical claims, experiments, and analyses were conceived,
carried out, and verified by the authors, who take full responsibility for the
content of this paper.

{
    \small
    \bibliographystyle{ieeenat_fullname}
    \bibliography{main}
}

\clearpage
\setcounter{page}{1}
\maketitlesupplementary

\section{Training Hyperparameters}
\label{sec:appendix_method}

We perform full fine-tuning of the layered MM-DiT ($22$B parameters) in
bfloat16 on the labeled dataset of \cref{sec:data}. We use AdamW
($\beta_1{=}0.9$, $\beta_2{=}0.999$, $\epsilon{=}10^{-8}$, weight decay
$0.01$) with a base learning rate of $2\times10^{-5}$. The learning rate is
linearly warmed up over the first five optimizer updates and then held
constant. Training runs for $2$ epochs with gradient
checkpointing on $8$ H100 GPUs and a global batch size of $8$. Images retain
their aspect ratios and are dynamically resized to at most $1{,}048{,}576$
pixels ($1024^2$), with both spatial dimensions divisible by $16$.

For inference, we use the Qwen-Image flow-matching scheduler with its dynamic
timestep shift and first-order Euler updates. We sample for $30$ steps with
denoising strength $1.0$, classifier-free guidance scale $4.0$, and an empty
negative prompt. Outputs are generated at the input resolution, rounded to
spatial dimensions divisible by $16$, without post-processing.

\section{Dataset Details}
\label{sec:appendix_data}
We expand on the synthetic Blender corpus of \cref{sec:data}. The corpus is
rendered in Blender (Cycles) from hand-assembled, license-free 3D scenes
augmented with Objaverse~\cite{deitke2023objaverse} assets, and provides two
aligned supervisions: a \textbf{decomposition} set of $31{,}909$
$(\text{scene},\text{bg},\text{fg})$ triplets and an \textbf{insertion} set of
$113{,}873$ pairs built from the same renders from different angles. 

\paragraph{Effect coverage.}
Because the effects are produced physically by the renderer rather than
annotated after the fact, every triplet carries whatever effects its object
actually induces; across the corpus these span five categories:
\begin{itemize}
  \item \textbf{Cast shadows}: Contact and cast shadows under directional
    sun and area lighting; present in nearly every scene.
  \item \textbf{Specular/Mirror reflections}: Reflections in water (pools,
    beaches), glossy floors, glass, and mirrors (mostly interior and public
    scenes).
  \item \textbf{Refraction/Transmission}: Light bending and tinting
    through transparent and translucent objects (glassware, bottles, liquids,
    windows).
  \item \textbf{Contact deformation}: Compliant surfaces that an object
    depresses or displaces (cushions, rugs, sand, foliage).
  \item \textbf{Emissive light sources}: Glow and colour-bleed cast onto the
    surroundings by lamps, screens, neon, and headlights, most prominent in
    night and urban scenes.
\end{itemize}

\paragraph{Composition.}
Both sets are drawn from five scene domains; \cref{tab:blender_composition}
gives the per-domain counts. The insertion set reuses every decomposition
triplet as a self pair (insert the object back into its own background,
$31{,}909$ pairs) and adds $81{,}964$ cross-perspective pairs, in which
the object cut from one camera is inserted into the background rendered from a
different camera of the same scene, enabling the model to synthesise the object's effect under a new viewpoint rather than copy pixels.

\begin{table}[t]
  \centering
  \small
  \begin{tabular}{lrr}
    \toprule
    Scene domain & Decomposition & Insertion \\
    \midrule
    Interior & 16{,}519 & 59{,}105 \\
    Urban    & 5{,}749  & 20{,}359 \\
    Public   & 3{,}442  & 12{,}934 \\
    Nature   & 3{,}691  & 12{,}094 \\
    Product/Studio  & 2{,}508  & 9{,}381  \\
    \midrule
    \textbf{Total} & \textbf{31{,}909} & \textbf{113{,}873} \\
    \bottomrule
  \end{tabular}
  \caption{\textbf{Synthetic Blender corpus composition} by scene domain: the
  decomposition $(\text{scene},\text{bg},\text{fg})$ triplets and the derived
  insertion pairs.}
  \label{tab:blender_composition}
\end{table}

Each domain is not a single template but a collection of many distinct,
hand-assembled scenes; \cref{tab:blender_scene_types} lists the recurring scene
types that populate each one.

\begin{table}[t]
  \centering
  \small
  \begin{tabular}{@{}l p{0.68\linewidth}@{}}
    \toprule
    Domain & Representative scene types \\
    \midrule
    Interior & bedrooms, living rooms, kitchens, bathrooms, classrooms,
    kids'/nursery rooms, corridors, lofts and studios, hotel, meditation and
    reading spaces, showrooms, conference rooms \\
    \addlinespace[2pt]
    Urban & city streets (day/night), cars on roads and in parking lots, gas
    stations, storefronts, subway entrances and underpasses, back alleys, city
    blocks, canals \\
    \addlinespace[2pt]
    Public & pedestrian streets, train and bus stations, convenience stores,
    restaurants, bars and caf\'es, markets, playgrounds, amusement parks,
    cemeteries \\
    \addlinespace[2pt]
    Nature & cottages and cabins, forests, lakes, rivers and shorelines,
    mountains, glaciers and caves, meadows and flower fields, beaches,
    winter/snow landscapes \\
    \addlinespace[2pt]
    Product/Studio & cosmetic, serum and perfume packshots, car studio shots,
    pedestal and backdrop product displays, packaging mockups under controlled
    studio lighting \\
    \bottomrule
  \end{tabular}
  \caption{\textbf{Representative scene types within each Blender domain.} Every
  domain spans many distinct hand-assembled scenes; listed are the recurring
  kinds that appear in each.}
  \label{tab:blender_scene_types}
\end{table}

\paragraph{Real and curated sources.}
To keep the model from over-fitting to synthetic renders, we convert several
real existing datasets into the same layered
$(\text{scene},\text{bg},\text{fg})$ format. In every case the conversion
reduces to three quantities: a foreground binary mask $M_{\mathrm{fg}}$, an RGBA
foreground layer $F=(I\odot M_{\mathrm{fg}})$ (intersection of the image with the binary object mask), and a clean background $B$; the scene is the source image
itself. We write $\Phi$ for an off-the-shelf object-removal inpainter
(Flux-Erase-Pro), $\odot$ for masked (Hadamard) selection, and $\cup$ for mask
union.

\textbf{DESOBA v1/v2}~\cite{desobav2} annotate, per real photograph $I$, a
foreground object mask $M_{o}$ and its cast-shadow mask $M_{s}$. We take the
 foreground region here to be the object together with its shadow, and
because no object-free image exists, we reconstruct the background by
inpainting that region:
\begin{equation}
\begin{aligned}
M_{\mathrm{fg}} &= M_{o}\cup M_{s}, &\qquad
F &= \big(I\odot M_{\mathrm{fg}}), \\
B &= \Phi\!\left(I,\,M_{\mathrm{fg}}\right), &\qquad
\text{scene} &= I .
\end{aligned}
\end{equation}
This yields $\approx\!32$K object-and-shadow pairs; the background is therefore a
reconstruction rather than a true capture, which bounds how clean the shadow
ground truth can be.

\textbf{PICA-100k}~\cite{pu2025picabench} instead provides real
(before, after) edit pairs in which inserting or altering an object
induces a physical effect. Each pair is
labelled by effect type, spanning refraction, deformation, reflection,
and light-propagation rather than shadows alone. We treat the after-image as the
scene, localise the effect-causing object with a Qwen3-VL~\cite{qwen3vl}
grounding prompt, and segment it with Grounded-SAM~2~\cite{groundedsam,sam2};
critically, the paired before-image is an object-free image, so it serves
as the clean background with no inpainting:
\begin{equation}
\begin{aligned}
M_{\mathrm{fg}} &= \mathrm{G\text{-}SAM2}\!\big(\mathrm{Qwen3\text{-}VL}(I_{\mathrm{after}})\big), \\
F &= \big(I_{\mathrm{after}}\odot M_{\mathrm{fg}}), \\
B &= I_{\mathrm{before}}, \qquad
\text{scene} = I_{\mathrm{after}} .
\end{aligned}
\end{equation}
PICA contributes $\approx\!53$K usable pairs and is another source of real-world, non-shadow effects with clean backgrounds.

\subsection{Effect of the synthetic data}
\label{sec:appendix_synth_ablation}
We ablate the contribution of the synthetic Blender corpus by comparing our
main identity model, trained on \textbf{real $+$ synthetic} data, against an otherwise-comparable checkpoint trained on the
\textbf{real data alone}.
\Cref{tab:synth_ablation} reports full-reference metrics on the real two-shot
ObjMove-A set and the hold-out set. Adding the synthetic corpus
improves \emph{every} metric on ObjMove-A removal and insertion, and most
metrics on curated removal, indicating that the rendered data contributes
beyond the real sources even though it is out-of-distribution for these real
benchmarks.\Cref{tab:synth_ablation_insfid} further isolates insertion
object-fidelity on both ObjMove-A and the curated held-out set: the synthetic
corpus improves most reference-based object-identity metrics on each set, with the two no-reference quality metrics (MUSIQ, MANIQA) essentially tied. This confirms
that the gain is in how faithfully the inserted object and its effect match the
reference rather than in generic image sharpness.

\begin{table}[t]
  \centering
  \small
  \resizebox{\linewidth}{!}{%
  \begin{tabular}{lccccc}
    \toprule
    Training data & PSNR$\uparrow$ & SSIM$\uparrow$ & LPIPS$\downarrow$ & FID$\downarrow$ & ReMOVE$\uparrow$ \\
    \midrule
    \multicolumn{6}{l}{\emph{ObjMove-A --- removal}} \\
    Real only          & 26.65 & 0.890 & 0.104 & 43.33 & 0.853 \\
    Real $+$ synthetic & \textbf{30.32} & \textbf{0.912} & \textbf{0.071} & \textbf{21.76} & \textbf{0.873} \\
    \midrule
    \multicolumn{6}{l}{\emph{ObjMove-A --- insertion (whole-scene)}} \\
    Real only          & 23.90 & 0.890 & 0.113 & 47.34 & -- \\
    Real $+$ synthetic & \textbf{25.52} & \textbf{0.907} & \textbf{0.088} & \textbf{37.35} & -- \\
    \midrule
    \multicolumn{6}{l}{\emph{Curated held-out --- removal}} \\
    Real only          & 24.28 & 0.773 & 0.210 & \textbf{60.95} & 0.769 \\
    Real $+$ synthetic & \textbf{24.93} & \textbf{0.787} & \textbf{0.205} & 66.63 & 0.769 \\

    \bottomrule
  \end{tabular}}
  \caption{\textbf{Effect of synthetic data.} Full-reference metrics for the
  model trained on real only vs 
 real $+$ synthetic on ObjMove-A and the curated held-out set. Better per row in \textbf{bold}; ReMOVE is removal-only.}
  \label{tab:synth_ablation}
\end{table}

\begin{table}[t]
  \centering
  \small
  \resizebox{\linewidth}{!}{%
  \begin{tabular}{lcccccc}
    \toprule
    Training data & CLIP-I$\uparrow$ & DINOv2$\uparrow$ & CUTE\textsuperscript{*}$\uparrow$ & DreamSim$\uparrow$ & MUSIQ$\uparrow$ & MANIQA$\uparrow$ \\
    \midrule
    \multicolumn{7}{l}{\emph{ObjMove-A --- insertion (object-fidelity)}} \\
    Real only          & \textbf{0.815} & 0.488 & 0.586 & 0.668 & 66.45 & 0.368 \\
    Real $+$ synthetic & 0.811 & \textbf{0.505} & \textbf{0.609} & \textbf{0.668} & \textbf{67.32} & \textbf{0.370} \\
    \midrule
    \multicolumn{7}{l}{\emph{Curated held-out --- insertion (object-fidelity)}} \\
    Real only          & 0.811 & 0.407 & 0.444 & 0.523 & \textbf{63.36} & \textbf{0.368} \\
    Real $+$ synthetic & \textbf{0.823} & \textbf{0.431} & \textbf{0.460} & \textbf{0.524} & 63.34 & 0.367 \\
    \bottomrule
  \end{tabular}}
  \caption{\textbf{Effect of synthetic data on insertion object-fidelity} on
  ObjMove-A and the curated held-out set.Better per row in \textbf{bold}.}
  \label{tab:synth_ablation_insfid}
\end{table}

\section{Additional Evaluations}
\label{sec:appendix_additional}
We provide further evaluations, protocols, and qualitative results.

\subsection{Reference Object-Removal Benchmarks}
\label{sec:appendix_removal}
Full reference-metric results on the standard object-removal benchmarks
(OBER-Test, OBER-Wild, and RORD-Val-343), moved here for space.

\paragraph{Protocol.}
Every system receives the same scene and, where applicable, the same binary
object masks.
Layered generation models like (Ours and the Qwen-Image-Layered baseline take the scene as the
layer input and the mask as the context channel, and we read the removed result
off the background layer.
Mask based inpainting models like LaMa, MAT, SD-Inpaint, PowerPaint~v2-1, OmniPaint fill
the masked region; SD-Inpaint and PowerPaint additionally take the prompt
\texttt{"remove the object along with its effects"}.
Commercial editors like GPT Image~2, Nano Banana get the scene,
the mask, and the instruction \texttt{"remove the object specified by the binary mask and its corresponding effects, leave no
traces/shadow/reflection"}.
For \emph{insertion}, each system instead receives the background scene, the
object RGBA image, and the position mask. Outputs are scored at the input resolution
with no post-processing.

\begin{table}[!ht]
  \centering
  \small
  \begin{tabular}{lc}
    \toprule
    System & ReMOVE$\uparrow$ \\
    \midrule
    \textbf{Ours}              & \textbf{0.912} \\
    GPT Image~2                & \dashuline{0.911} \\
    OmniPaint                  & 0.902 \\
    Nano Banana                & 0.853 \\
    PowerPaint v2-1            & 0.808 \\
    Qwen-Image-Edit-Plus       & 0.806 \\
    Qwen-Layered-Ctrl.\ (base) & 0.756 \\
    LaMa                       & 0.744 \\
    MAT                        & 0.690 \\
    SD-Inpaint (SD1.5)         & 0.682 \\
    \bottomrule
  \end{tabular}
  \caption{In-the-wild removal on \textbf{OBER-Wild} ($n{=}302$), reference-free
  ReMOVE only. ReMOVE spans a narrow band and rewards homogeneous outputs; see text.}
  \label{tab:oberwild}
\end{table}
\begin{table}[!ht]
  \centering
  \resizebox{\linewidth}{!}{%
  \begin{tabular}{lccccc}
    \toprule
    System & PSNR$\uparrow$ & SSIM$\uparrow$ & LPIPS$\downarrow$ & FID$\downarrow$ & ReMOVE$\uparrow$ \\
    \midrule
    \textbf{Ours}     & \textbf{30.90} & 0.908 & \dashuline{0.064} & \dashuline{26.81} & 0.862 \\
    OmniPaint                  & \dashuline{29.06} & 0.862 & \textbf{0.052} & \textbf{20.81} & \dashuline{0.869} \\
    GPT Image~2                & 28.62 & 0.868 & 0.069 & 34.25 & \textbf{0.877} \\
    Nano Banana                & 28.22 & 0.836 & 0.090 & 44.88 & 0.840 \\
    LaMa                       & 25.45 & \textbf{0.945} & 0.071 & 86.21 & 0.728 \\
    MAT                        & 24.87 & \dashuline{0.939} & 0.079 & 100.98 & 0.657 \\
    Qwen-Image-Edit-Plus       & 24.67 & 0.788 & 0.107 & 54.29 & 0.814 \\
    PowerPaint v2-1            & 22.66 & 0.717 & 0.161 & 91.77 & 0.797 \\
    SD-Inpaint (SD1.5)         & 22.06 & 0.706 & 0.135 & 117.86 & 0.723 \\
    Qwen-Layered-Ctrl.\ (base) & 14.21 & 0.531 & 0.646 & 250.93 & 0.785 \\
    \bottomrule
  \end{tabular}}
  \caption{Object removal on \textbf{OBER-Test}. Best in \textbf{bold}, second best \dashuline{dashed-underlined}.}
  \label{tab:ober}
\end{table}

\begin{table}[!ht]
  \centering
  \resizebox{\linewidth}{!}{%
  \begin{tabular}{lccccc}
    \toprule
    System & PSNR$\uparrow$ & SSIM$\uparrow$ & LPIPS$\downarrow$ & FID$\downarrow$ & ReMOVE$\uparrow$ \\
    \midrule
    \textbf{Ours}     & \textbf{24.21} & \dashuline{0.765} & \dashuline{0.126} & 33.67 & 0.784 \\
    OmniPaint                  & \dashuline{22.74} & \textbf{0.780} & \textbf{0.118} & \textbf{26.06} & 0.781 \\
    GPT Image~2                & 21.44 & 0.629 & 0.165 & 40.36 & \textbf{0.788} \\
    PowerPaint v2-1            & 21.07 & 0.637 & 0.202 & 48.43 & 0.785 \\
    LaMa                       & 20.24 & 0.561 & 0.173 & \dashuline{31.57} & 0.780 \\
    SD-Inpaint (SD1.5)         & 19.51 & 0.585 & 0.275 & 80.80 & 0.782 \\
    Nano Banana                & 18.36 & 0.516 & 0.193 & 78.92 & 0.768 \\
    Qwen-Image-Edit-Plus       & 16.35 & 0.514 & 0.304 & 103.17 & 0.772 \\
    Qwen-Layered-Ctrl.\ (base) & 14.78 & 0.498 & 0.639 & 189.49 & 0.813 \\
    \bottomrule
  \end{tabular}}
  \caption{Object removal on \textbf{RORD-Val-343}. Best in \textbf{bold}, second best \dashuline{dashed-underlined}.}
  \label{tab:rord}
\end{table}

\begin{figure}[t]
  \centering
  \includegraphics[width=\linewidth]{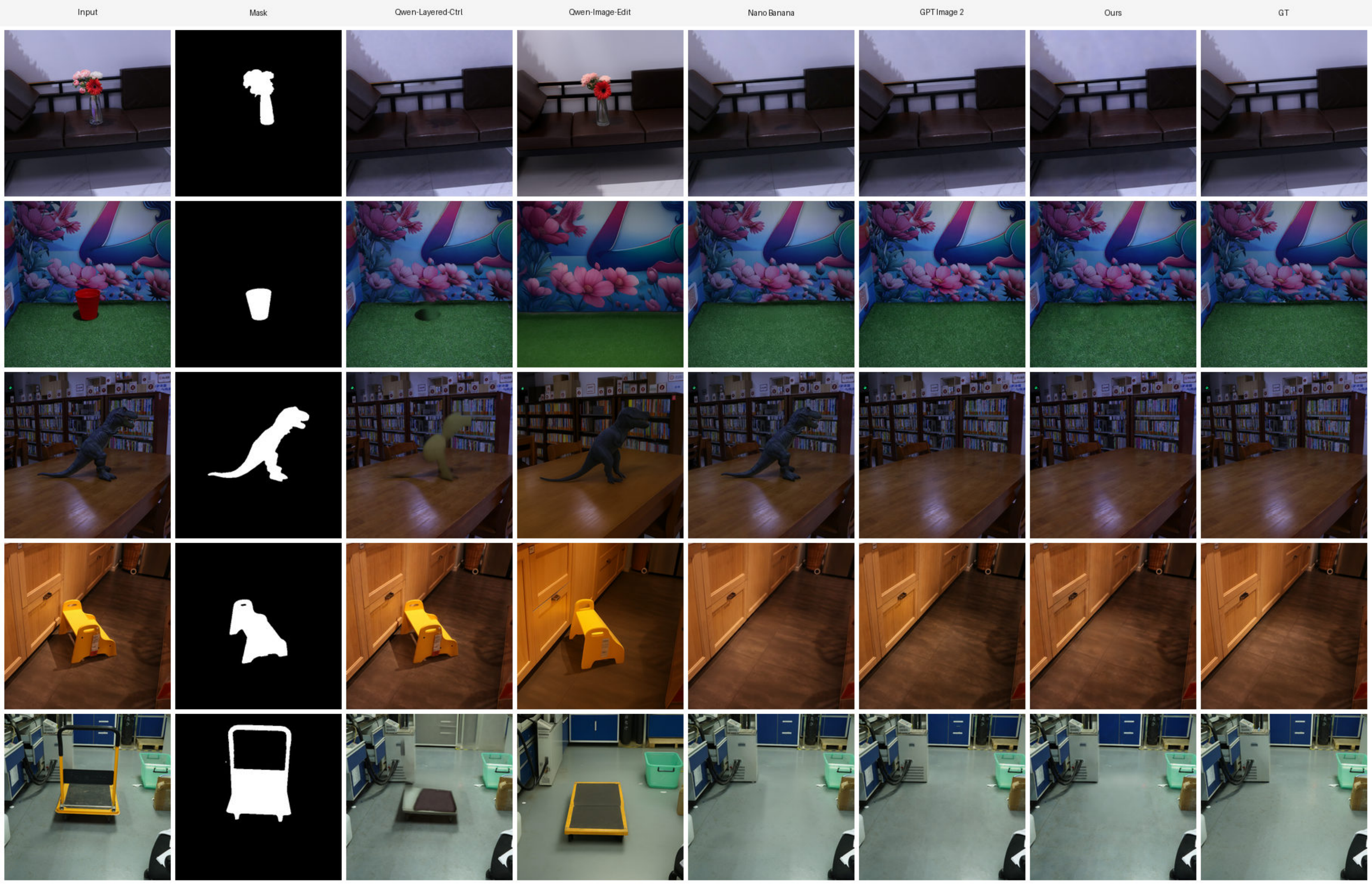}
  \caption{Qualitative object removal on \textbf{OBER-Test}. Columns:
  input, region mask, the two open baselines (Qwen-Image-Layered, Qwen-Image-Edit-Plus),
  the two commercial baselines (Nano Banana, GPT~Image~2), ours, and ground truth.}
  \label{fig:qual_test}
\end{figure}
\begin{figure}[t]
  \centering
  \includegraphics[width=\linewidth]{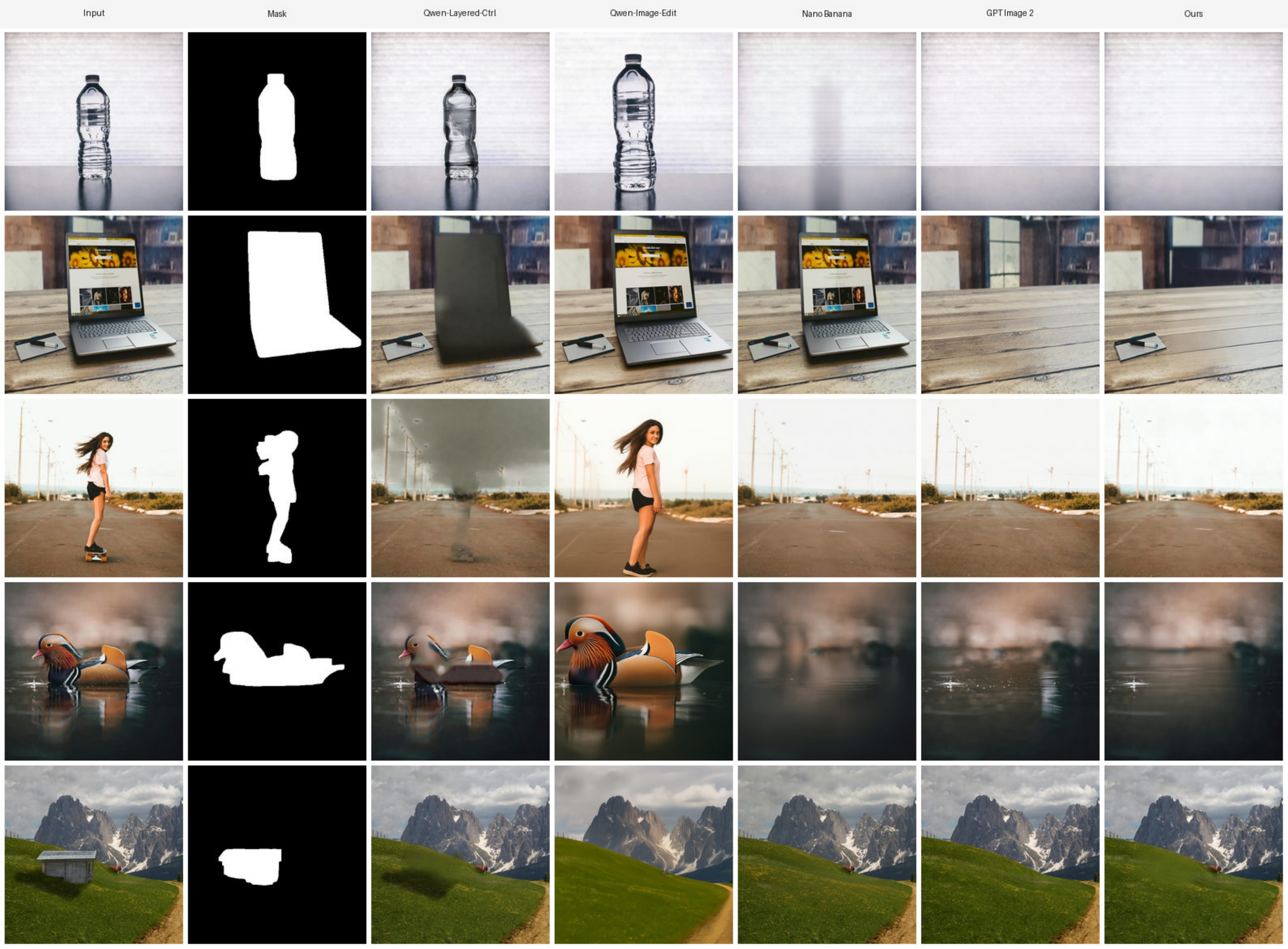}
  \caption{Qualitative in-the-wild removal on \textbf{OBER-Wild} (no ground truth;
  the trailing GT column is omitted). Column order otherwise as in
  \cref{fig:qual_test}.}
  \label{fig:qual_wild}
\end{figure}
\begin{figure}[t]
  \centering
  \includegraphics[width=\linewidth]{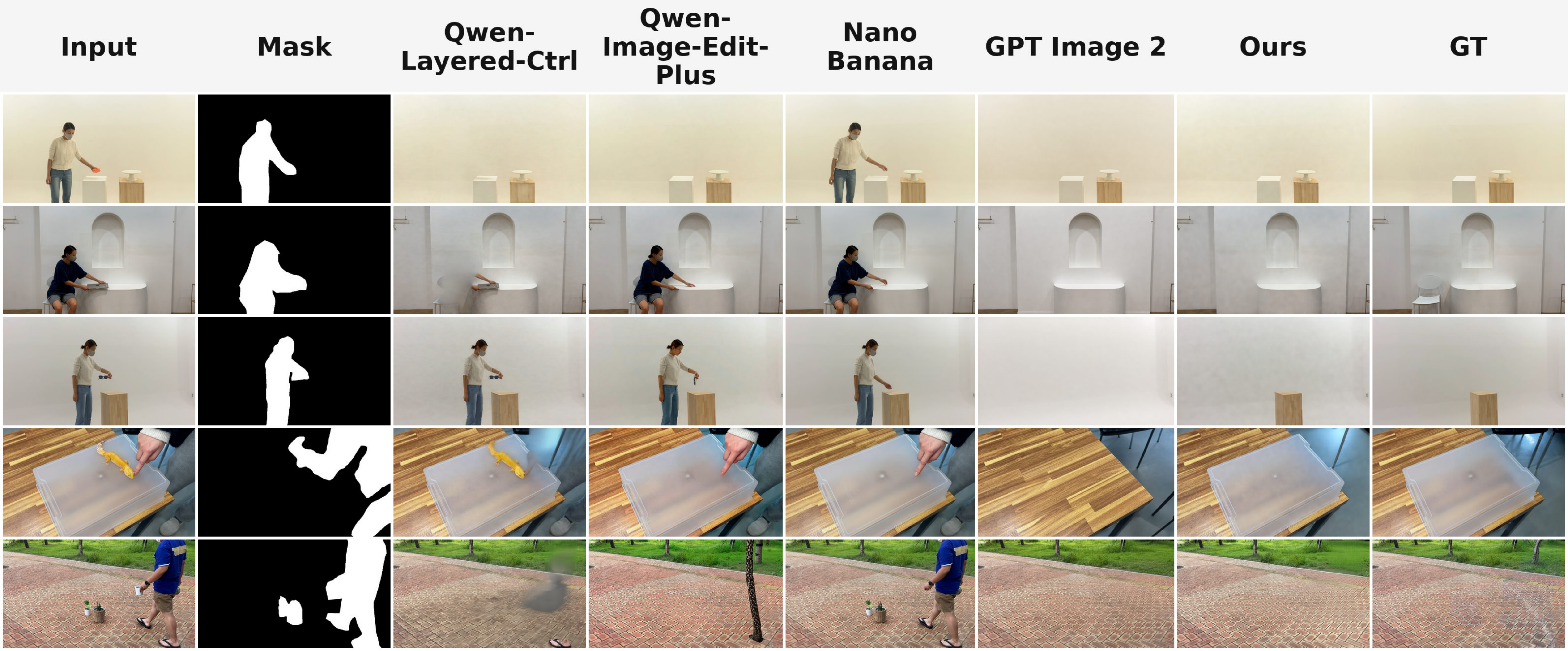}
  \caption{Qualitative object removal on \textbf{RORD-Val}. Column order otherwise as in
  \cref{fig:qual_test}.}
  \label{fig:qual_rord}
\end{figure}

\subsection{VLM-Judge Protocol and Prompts}
\label{sec:vlm_prompts}
\begin{figure}[t]
  \centering
  \includegraphics[width=\linewidth]{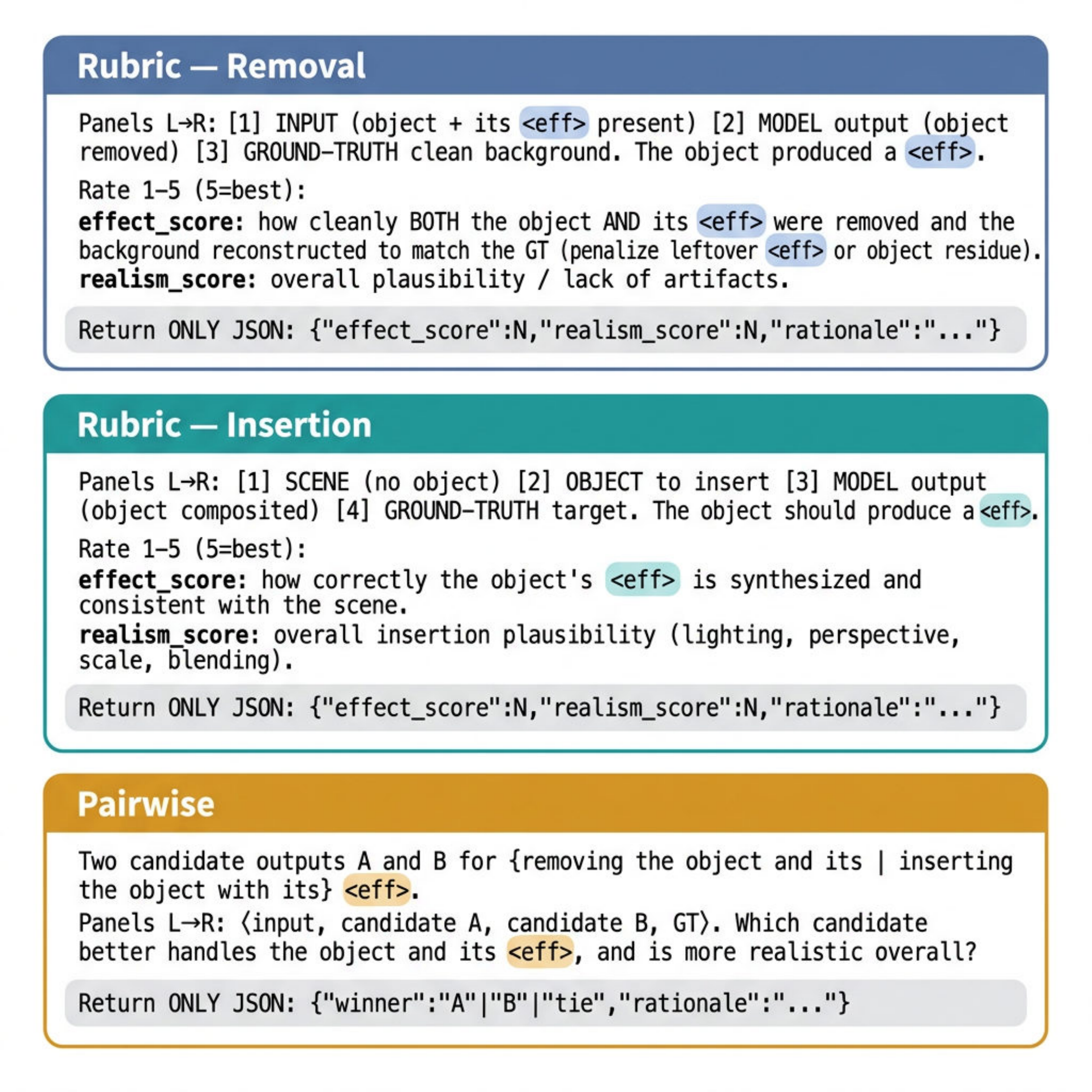}
  \caption{\textbf{VLM judge prompts} Evaluation instructions supplied to each VLM judge for scoring different models on the hold out set }
  \label{fig:vlmprompt}
\end{figure}

We detail the effect-aware VLM-judge evaluation referenced in
\cref{sec:vlm}. Each sample is rendered as a single labeled panel strip and
scored under two modes. In the rubric mode, the judge sees the input, the
model output, and the ground truth, and returns an \textbf{effect} score and a
\textbf{realism} score on a $1$--$5$ scale as strict JSON. In the
pairwise mode, the judge sees our output and a baseline output as
anonymized candidates \texttt{A}/\texttt{B} (order randomized per sample to
remove position bias) and picks the winner. The effect name
$\langle\textit{eff}\rangle$ is instantiated per sample from the map
\{\emph{cast shadow}, \emph{mirror/specular reflection},
\emph{refraction/translucency (glass/caustics)}, \emph{lighting change
(glow/color-bleed on surroundings)}, \emph{deformation/warping of the scene}\}.
The exact templates are shown in figure ~\ref{fig:vlmprompt}

\begin{figure*}[p]
  \centering
  \includegraphics[width=\linewidth,height=0.9\textheight,keepaspectratio]{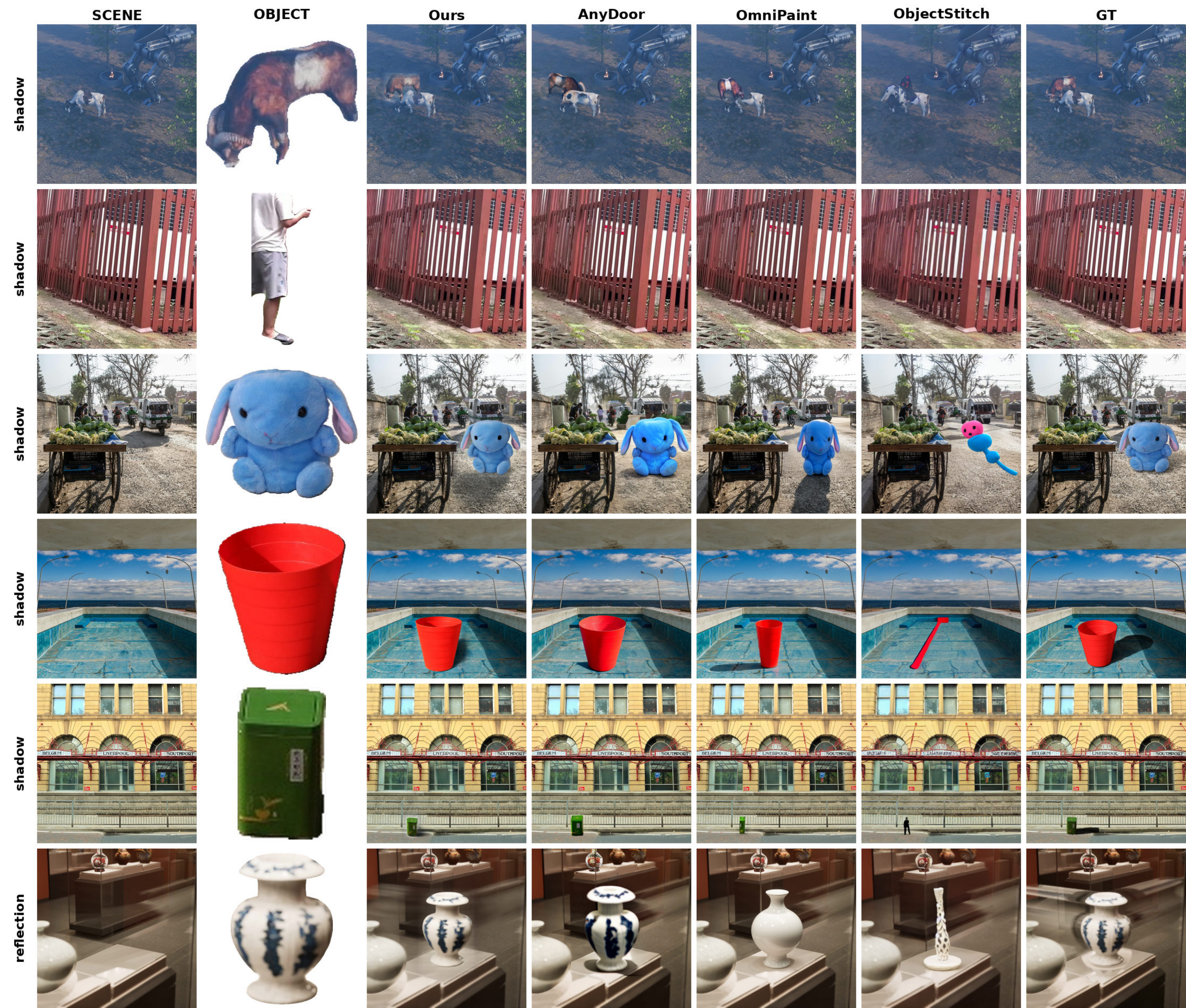}
  \caption{Effect-aware object insertion on the hold out set,
  grouped by effect (rows). Columns: input \textbf{scene}, the \textbf{object}
  to insert, \textbf{Ours}, \textbf{AnyDoor}, \textbf{OmniPaint},
  \textbf{ObjectStitch}, and the \textbf{ground-truth} target. Our model
  synthesizes the object's physical effect (cast shadow, reflection, refraction,
  lighting, deformation) and places it at the appropriate scale, matching the ground
  truth, whereas the baselines tend to paste a sharp but physically inconsistent
  or mis-scaled cutout.}
  \label{fig:rebal_insert_gallery}
\end{figure*}

\paragraph{Results.}
\Cref{tab:vlm_rubric} reports the per-judge effect and realism
scores. \Cref{fig:rebal_insert_gallery}
shows this qualitatively.

\paragraph{Per-effect breakdown.}
\Cref{tab:vlm_rubric_removal_percat,tab:vlm_rubric_insert_percat} expand the
consensus rubric ( mean scores of all 4 VLM judges) of \cref{tab:vlm_rubric} across the five effect categories. Our model attains the best consensus effect
score overall on both tasks and on most individual effects. 
Realism is led on removal by GPT Image~2 and on insertion by us.

\begin{table}[t]
  \centering
  \resizebox{\linewidth}{!}{%
  \begin{tabular}{lcccccc}
    \toprule
    System & Shadow & Refl. & Refr. & Light. & Deform. & All \\
    \midrule
    \textbf{Ours}  & \textbf{3.98}\,/\,3.94 & \textbf{4.38}\,/\,\textbf{4.44} & 3.01\,/\,3.33 & \textbf{3.66}\,/\,\textbf{4.14} & \textbf{2.51}\,/\,3.19 & \textbf{3.50}\,/\,3.81 \\
    OmniPaint      & \textbf{3.98}\,/\,4.18 & \dashuline{4.03}\,/\,4.32 & \dashuline{3.08}\,/\,3.70 & 3.07\,/\,3.73 & 2.39\,/\,3.53 & 3.31\,/\,3.89 \\
    LaMa           & 2.09\,/\,2.54 & 2.34\,/\,3.07 & 1.84\,/\,2.56 & 2.57\,/\,3.28 & 1.82\,/\,2.56 & 2.13\,/\,2.80 \\
    MAT            & 2.08\,/\,2.44 & 2.23\,/\,2.66 & 1.83\,/\,2.44 & 2.53\,/\,3.24 & 1.77\,/\,2.29 & 2.09\,/\,2.61 \\
    GPT Image~2    & \dashuline{3.65}\,/\,\textbf{4.19} & 3.75\,/\,4.31 & \textbf{3.28}\,/\,\textbf{3.95} & \dashuline{3.40}\,/\,4.10 & \dashuline{2.45}\,/\,\textbf{4.00} & \dashuline{3.32}\,/\,\textbf{4.11} \\
    Nano Banana    & 2.81\,/\,3.91 & 3.43\,/\,4.30 & 2.86\,/\,3.77 & 2.88\,/\,3.92 & 2.16\,/\,3.69 & 2.83\,/\,3.92 \\
    \bottomrule
  \end{tabular}}
  \caption{\textbf{Per-effect consensus scores on removal}. Each cell is \emph{effect\,/\,realism} ($1$--$5$, $\uparrow$),
  averaged over the four judges. The best effect and realism scores in each
  column are in \textbf{bold}; the second-best effect score is \dashuline{dashed-underlined}.}
  \label{tab:vlm_rubric_removal_percat}
\end{table}

\begin{table}[t]
  \centering
  \resizebox{\linewidth}{!}{%
  \begin{tabular}{lcccccc}
    \toprule
    System & Shadow & Refl. & Refr. & Light. & Deform. & All \\
    \midrule
    \textbf{Ours}  & \dashuline{2.78}\,/\,\textbf{3.09} & \dashuline{2.72}\,/\,3.24 & \dashuline{2.67}\,/\,2.73 & \textbf{2.83}\,/\,\textbf{3.31} & \textbf{2.40}\,/\,2.76 & \textbf{2.68}\,/\,\textbf{3.02} \\
    AnyDoor        & 2.69\,/\,2.85 & 2.38\,/\,2.76 & 2.38\,/\,2.34 & 2.59\,/\,3.05 & \dashuline{2.39}\,/\,2.88 & 2.49\,/\,2.78 \\
    OmniPaint      & 2.72\,/\,2.99 & 2.57\,/\,2.79 & 2.44\,/\,2.47 & 2.52\,/\,3.01 & 2.19\,/\,2.72 & 2.49\,/\,2.79 \\
    ObjectStitch   & 2.07\,/\,2.12 & 2.04\,/\,2.36 & 2.04\,/\,2.09 & 2.12\,/\,2.49 & 2.01\,/\,2.41 & 2.06\,/\,2.30 \\
    GPT Image~2    & 2.72\,/\,2.99 & \textbf{2.91}\,/\,\textbf{3.29} & 2.51\,/\,2.59 & \dashuline{2.70}\,/\,3.27 & 2.02\,/\,\textbf{2.93} & 2.57\,/\,3.01 \\
    Nano Banana    & \textbf{2.86}\,/\,2.91 & 2.70\,/\,2.97 & \textbf{2.77}\,/\,\textbf{2.78} & 2.68\,/\,3.20 & 2.09\,/\,2.77 & \dashuline{2.62}\,/\,2.93 \\
    \bottomrule
  \end{tabular}}
  \caption{\textbf{Per-effect consensus scores on insertion}. Each cell is \emph{effect\,/\,realism} ($1$--$5$, $\uparrow$),
  averaged over the four judges. The best effect and realism scores in each
  column are in \textbf{bold}; the second-best effect score is \dashuline{dashed-underlined}.}
  \label{tab:vlm_rubric_insert_percat}
\end{table}


\begin{table}[t]
  \centering
  \small
  \begin{tabular}{lcc}
    \toprule
    & Removal & Insertion \\
    \midrule
    Opus 5.5 vs.\ GPT-5.6      & 0.80 & 0.80 \\
    Opus 5.5 vs.\ Llama4-Mav   & 0.54 & 0.62 \\
    Opus 5.5 vs.\ Grok-4.6     & 0.67 & 0.78 \\
    GPT-5.6 vs.\ Llama4-Mav    & 0.56 & 0.62 \\
    GPT-5.6 vs.\ Grok-4.6      & 0.69 & 0.73 \\
    Llama4-Mav vs.\ Grok-4.6   & 0.69 & 0.61 \\
    \midrule
    Fleiss $\kappa$            & 0.32 & 0.33 \\
    Krippendorff $\alpha$      & 0.30 & 0.33 \\
    Kendall $W$                & 0.78 & 0.93 \\
    $n$ (full-agree subset)    & 172  & 192  \\
    \bottomrule
  \end{tabular}
  \caption{\textbf{Inter-judge agreement} on the curated sets
  (\cref{sec:vlm}): pairwise exact-agreement, Fleiss $\kappa$, Krippendorff
  $\alpha$, and Kendall's $W$ (rank concordance).}
  \label{tab:vlm_agree}
\end{table}

%


\paragraph{Head-to-head preference.}
In the pairwise comparison
(\cref{tab:vlm_pairwise_removal,tab:vlm_pairwise_insertion}), each judge picks between
our output and Omnipaint, the state of the art model for object removal and insertion, with the presentation order randomised. The outcome is
decisive for insertion: our model wins the consensus head-to-head in every effect
category ($0.64$ overall) and is preferred by all four judges. On removal it
reaches parity with the field ($0.50$ consensus), winning lighting clearly and
tying on shadow, reflection, and deformation; refraction ($0.35$) is the one
category where OmniPaint, the state of the art for object removal, is picked over
us. Inspecting those refraction cases, the gap is one of background realism
rather than effect removal: both systems eliminate the refractor and its
distortion, but the losing samples are dominated by strong lenses (magnifiers
over text, tiled corridors),
so the judges reward OmniPaint's smoother inpainting of the background like fine text and distorted corridors. Overall, the two tables show our model is competitive with specialist SOTA models on overall object removal while also leading in downstream insertion tasks.

\begin{table}[t]
  \centering
  \resizebox{\linewidth}{!}{%
  \begin{tabular}{lcccccc}
    \toprule
    Judge & Shadow & Refl. & Refr. & Light. & Deform. & All \\
    \midrule
    Opus 5.5   & 0.38 & 0.47 & 0.25 & \textbf{0.75} & 0.47 & 0.47 \\
    GPT-5.6    & 0.44 & \textbf{0.54} & 0.30 & \textbf{0.85} & \textbf{0.58} & \textbf{0.53} \\
    Llama4-Mav & \textbf{0.62} & 0.42 & 0.47 & 0.40 & \textbf{0.50} & 0.48 \\
    Grok-4.6   & \textbf{0.50} & \textbf{0.55} & 0.38 & \textbf{0.65} & 0.45 & \textbf{0.51} \\
    \midrule
    Consensus  & 0.48 & 0.49 & 0.35 & \textbf{0.66} & \textbf{0.50} & \textbf{0.50} \\
    \bottomrule
  \end{tabular}}
  \caption{\textbf{Pairwise win-rate on removal} of Ours vs.\ the baseline
  field, per judge and effect (and panel consensus). WR$\,\ge\!0.5$ in
  \textbf{bold}.}
  \label{tab:vlm_pairwise_removal}

  \vspace{3pt}
  \resizebox{\linewidth}{!}{%
  \begin{tabular}{lcccccc}
    \toprule
    Judge & Shadow & Refl. & Refr. & Light. & Deform. & All \\
    \midrule
    Opus 5.5   & \textbf{0.57} & \textbf{0.78} & \textbf{0.62} & \textbf{0.62} & \textbf{0.65} & \textbf{0.65} \\
    GPT-5.6    & \textbf{0.88} & \textbf{0.80} & \textbf{0.59} & \textbf{0.68} & \textbf{0.70} & \textbf{0.73} \\
    Llama4-Mav & \textbf{0.57} & 0.45 & \textbf{0.60} & 0.47 & \textbf{0.65} & \textbf{0.55} \\
    Grok-4.6   & \textbf{0.62} & \textbf{0.80} & \textbf{0.65} & 0.47 & \textbf{0.60} & \textbf{0.63} \\
    \midrule
    Consensus  & \textbf{0.66} & \textbf{0.71} & \textbf{0.61} & \textbf{0.56} & \textbf{0.65} & \textbf{0.64} \\
    \bottomrule
  \end{tabular}}
  \caption{\textbf{Pairwise win-rate on insertion} of Ours vs.\ the baseline
  field, per judge and effect (and panel consensus). WR$\,\ge\!0.5$ in
  \textbf{bold}.}
  \label{tab:vlm_pairwise_insertion}
\end{table}
\FloatBarrier

\subsection{Foreground-Layer Fidelity}
\label{sec:fglayer}
Decomposition emits not only the clean background but also the extracted
foreground RGBA layer. We score this layer against the ground-truth
foreground on the hold out set. We measure three things: object appearance
(CLIP-I, DINOv2, CUTE, DreamSim), silhouette accuracy (alpha-IoU of the predicted vs.\ GT mask), and
pixel fidelity (PSNR, SSIM, LPIPS). We compare our
fine-tuned model against two references:
\textbf{Matte Anything}~\cite{yao2024matteanything}, and the Qwen-Image-Layered baseline before task-specific fine-tuning.

\Cref{tab:fglayer} shows our model extracts the object faithfully
 and leads on every metric.
\textbf{Matte Anything} matches our model much more
closely on appearance (CLIP-I $0.90$) than on silhouette  or pixel fidelity),
because it returns a layer that recovers the visible part of the  the object but
doesn't recover the amodal parts that the ground truth
foreground layer includes. The Qwen Image Layered baseline frequently returns the whole
scene or a near-empty layer. Together this confirms that the layered backbone
becomes a faithful, effect-aware extractor only after fine-tuning, and that its
foreground layer is closer to the true decomposition than a strong dedicated
matting baseline.

\begin{table}[t]
  \centering
  \resizebox{\linewidth}{!}{%
  \begin{tabular}{lcccccccc}
    \toprule
    & \multicolumn{4}{c}{Appearance} & Shape & \multicolumn{3}{c}{Pixel (in-alpha)} \\
    \cmidrule(lr){2-5}\cmidrule(lr){6-6}\cmidrule(lr){7-9}
    Model & CLIP-I$\uparrow$ & DINOv2$\uparrow$ & CUTE$\uparrow$ & DreamSim$\uparrow$ & IoU$\uparrow$ & PSNR$\uparrow$ & SSIM$\uparrow$ & LPIPS$\downarrow$ \\
    \midrule
    \textbf{Ours}              & \textbf{0.941} & \textbf{0.781} & \textbf{0.836} & \textbf{0.891} & \textbf{0.846} & \textbf{22.54} & \textbf{0.860} & \textbf{0.114} \\
    Matte Anything             & \dashuline{0.896} & \dashuline{0.642} & \dashuline{0.686} & \dashuline{0.761} & \dashuline{0.532} & \dashuline{11.38} & \dashuline{0.722} & \dashuline{0.306} \\
    Qwen-Layered-Ctrl.\ (base) & 0.800 & 0.336 & 0.401 & 0.449 & 0.238 & 12.29 & 0.614 & 0.481 \\
    \bottomrule
  \end{tabular}}
  \caption{\textbf{Foreground-layer fidelity} evaluations on the predicted fg vs.\ GT fg.Best in \textbf{bold}, second \dashuline{dashed}.}
  \label{tab:fglayer}
\end{table}

\subsection{Background Drift}
\label{sec:appendix_drift}
\begin{figure*}[p]
  \centering
  \includegraphics[width=\linewidth]{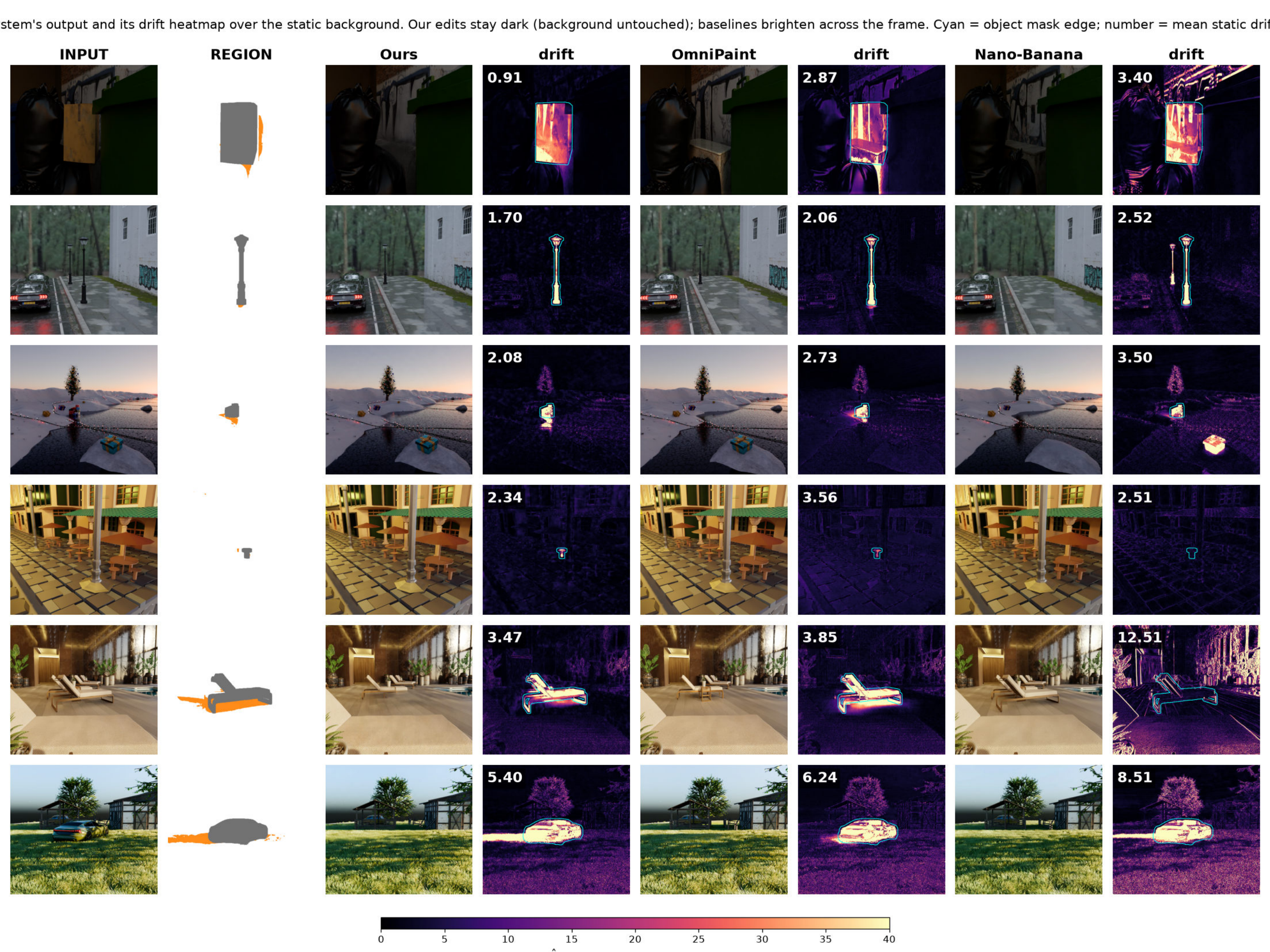}
  \caption{\textbf{Background-drift maps: object removal}. For each system we
  show its actual output and the $|\hat{I}-I_{\mathrm{ref}}|$ drift
  heatmap over the scored static background (colorbar: $0$ = unchanged, $40{+}$ =
  fully repainted). Columns: input; region map (white = scored static region,
  grey = object mask, orange = pixels changed by the effect in the
  ground truth, hence excluded); then an (output, drift) pair per system. The number at the top left is that sample's mean static drift. Every output looks clean, but the heatmaps show
  our edits leave the background almost untouched (dark, with drift confined to a
  thin band at the object), whereas OmniPaint and especially Nano-Banana brighten
  across the whole frame.}
  \label{fig:drift}
\end{figure*}

\begin{figure*}[p]
  \centering
  \includegraphics[width=\linewidth]{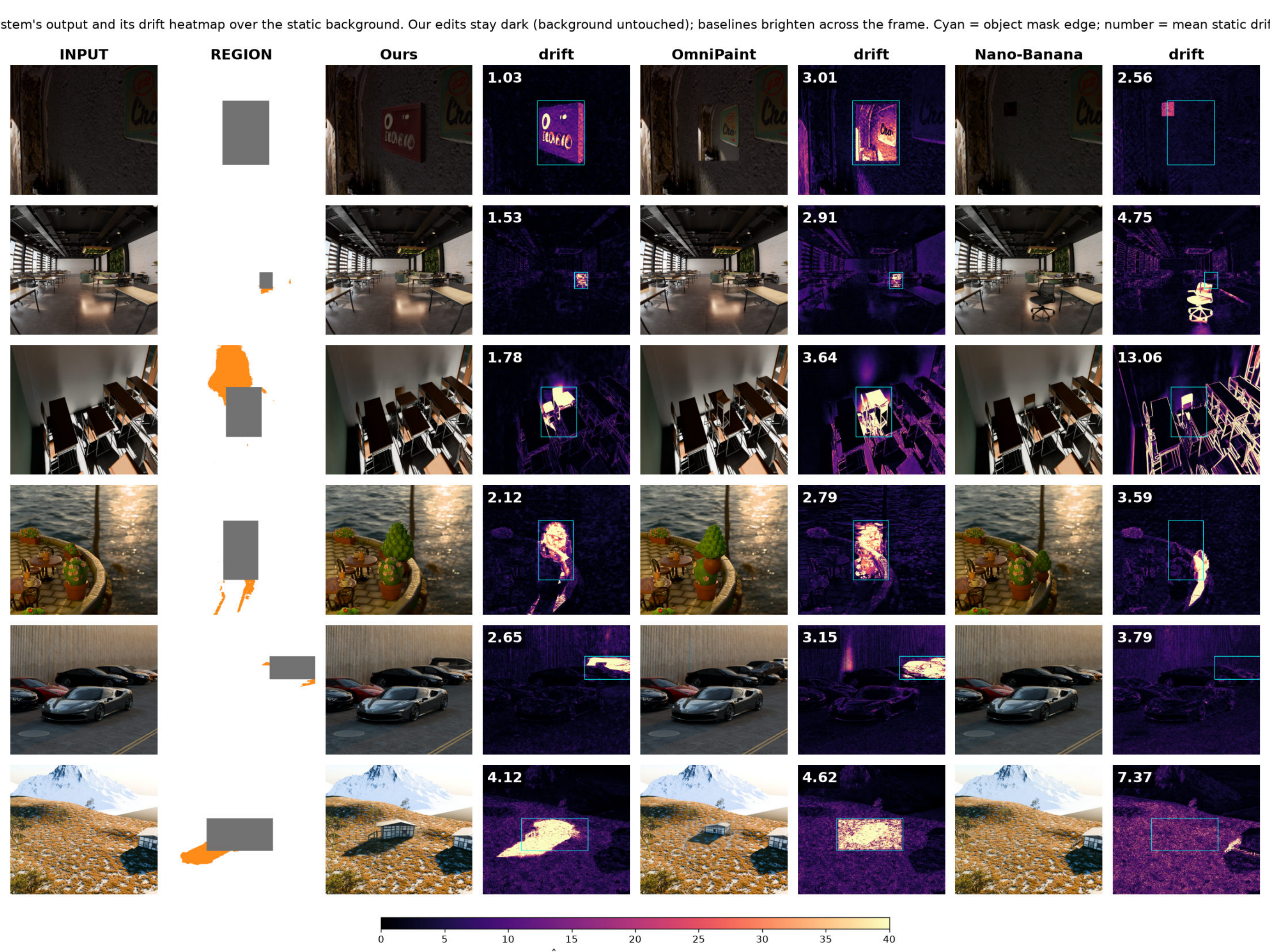}
  \caption{\textbf{Background-drift maps : object insertion}
  as in \cref{fig:drift} but for insertion, where the reference is the empty
  scene. Our model confines drift to the inserted object and its appropriate effect region, whereas OmniPaint and
  especially Nano-Banana repaint the surrounding regions too.}
  \label{fig:drift_insert}
\end{figure*}

We visualise how much each system disturbs the static background,the
part of the scene the edit should leave untouched, by overlaying the per-pixel
drift $|\hat I - I_{\mathrm{ref}}|$ against the reference, restricted to the
scored static region (the object mask and the pixels the effect legitimately
changes are excluded). \Cref{fig:drift,fig:drift_insert} show that our edits sit
close to the achievable floor, confining drift to a thin band at the object,
whereas OmniPaint and especially Nano-Banana brighten the whole frame.


\subsection{Effectiveness of Identity-Preservation Loss}
\label{sec:appendix_figures}
We ablate the insertion identity term $\mathcal{L}_{\mathrm{DINO}}$
(\cref{sec:method}) on the ObjMove-A set and the  hold-out set, comparing our
identity-fine-tuned model, trained with
$\mathcal{L}_{\mathrm{flow}}+\lambda\mathcal{L}_{\mathrm{DINO}}$, against a
checkpoint trained with the flow loss alone (no identity
term). \Cref{tab:dino_ablation} shows the same picture on both benchmarks: the
DINO loss leaves removal and whole-scene insertion essentially
unchanged,but improves inserted-object fidelity. The gain is
large on the real ObjMove-A set and holds in the same direction, if smaller, on the
curated set. The identity loss thus buys better
object preservation at negligible cost to the rest of the frame, on both the
real and curated benchmarks.

\begin{table}[t]
  \centering
  \resizebox{\linewidth}{!}{%
  \begin{tabular}{l cc cc}
    \toprule
    & \multicolumn{2}{c}{ObjMove-A ($n{=}200$)} & \multicolumn{2}{c}{Curated ($n{=}200$)} \\
    \cmidrule(lr){2-3}\cmidrule(lr){4-5}
    Metric & Flow\textsuperscript{$\dagger$} & $+\mathcal{L}_{\mathrm{DINO}}$ & Flow\textsuperscript{$\dagger$} & $+\mathcal{L}_{\mathrm{DINO}}$ \\
    \midrule
    \multicolumn{5}{l}{\emph{Object removal}} \\
    PSNR$\uparrow$    & \textbf{30.65} & 30.32 & \textbf{25.35} & 24.93 \\
    SSIM$\uparrow$    & 0.911 & \textbf{0.912} & \textbf{0.789} & 0.787 \\
    LPIPS$\downarrow$ & 0.077 & \textbf{0.071} & \textbf{0.205} & 0.205 \\
    FID$\downarrow$   & \textbf{16.03} & 21.76 & \textbf{58.21} & 66.63 \\
    ReMOVE$\uparrow$  & \textbf{0.872} & 0.873 & \textbf{0.771} & 0.769 \\
    \midrule
    \multicolumn{5}{l}{\emph{Object insertion --- whole-scene}} \\
    PSNR$\uparrow$    & \textbf{26.40} & 25.52 & \textbf{21.82} & 21.20 \\
    SSIM$\uparrow$    & \textbf{0.912} & 0.907 & \textbf{0.785} & 0.777 \\
    LPIPS$\downarrow$ & \textbf{0.085} & 0.088 & \textbf{0.212} & 0.220 \\
    FID$\downarrow$   & 38.67 & \textbf{37.35} & \textbf{72.20} & 77.49 \\
    \midrule
    \multicolumn{5}{l}{\emph{Object insertion --- object fidelity}} \\
    CLIP-I$\uparrow$   & 0.779 & \textbf{0.811} & 0.801 & \textbf{0.823} \\
    DINOv2$\uparrow$   & 0.297 & \textbf{0.505} & 0.375 & \textbf{0.431} \\
    CUTE$\uparrow$     & 0.423 & \textbf{0.609} & 0.423 & \textbf{0.460} \\
    DreamSim$\uparrow$ & 0.562 & \textbf{0.668} & 0.497 & \textbf{0.524} \\
    MUSIQ$\uparrow$    & 51.51 & \textbf{67.32} & \textbf{63.48} & 63.34 \\
    MANIQA$\uparrow$   & 0.296 & \textbf{0.370} & \textbf{0.370} & 0.367 \\
    \bottomrule
  \end{tabular}}
  \caption{\textbf{Ablation of the DINO identity loss} on ObjMove-A and the
  curated hold-out set. ``Flow''\textsuperscript{$\dagger$}
  trains with $\mathcal{L}_{\mathrm{flow}}$ alone;
  ``$+\mathcal{L}_{\mathrm{DINO}}$'' (our model) adds the insertion identity
  term.
  Best per benchmark in \textbf{bold}.}
  \label{tab:dino_ablation}
\end{table}

\begin{figure*}[p]
  \centering
  \includegraphics[width=\linewidth,height=0.9\textheight,keepaspectratio]{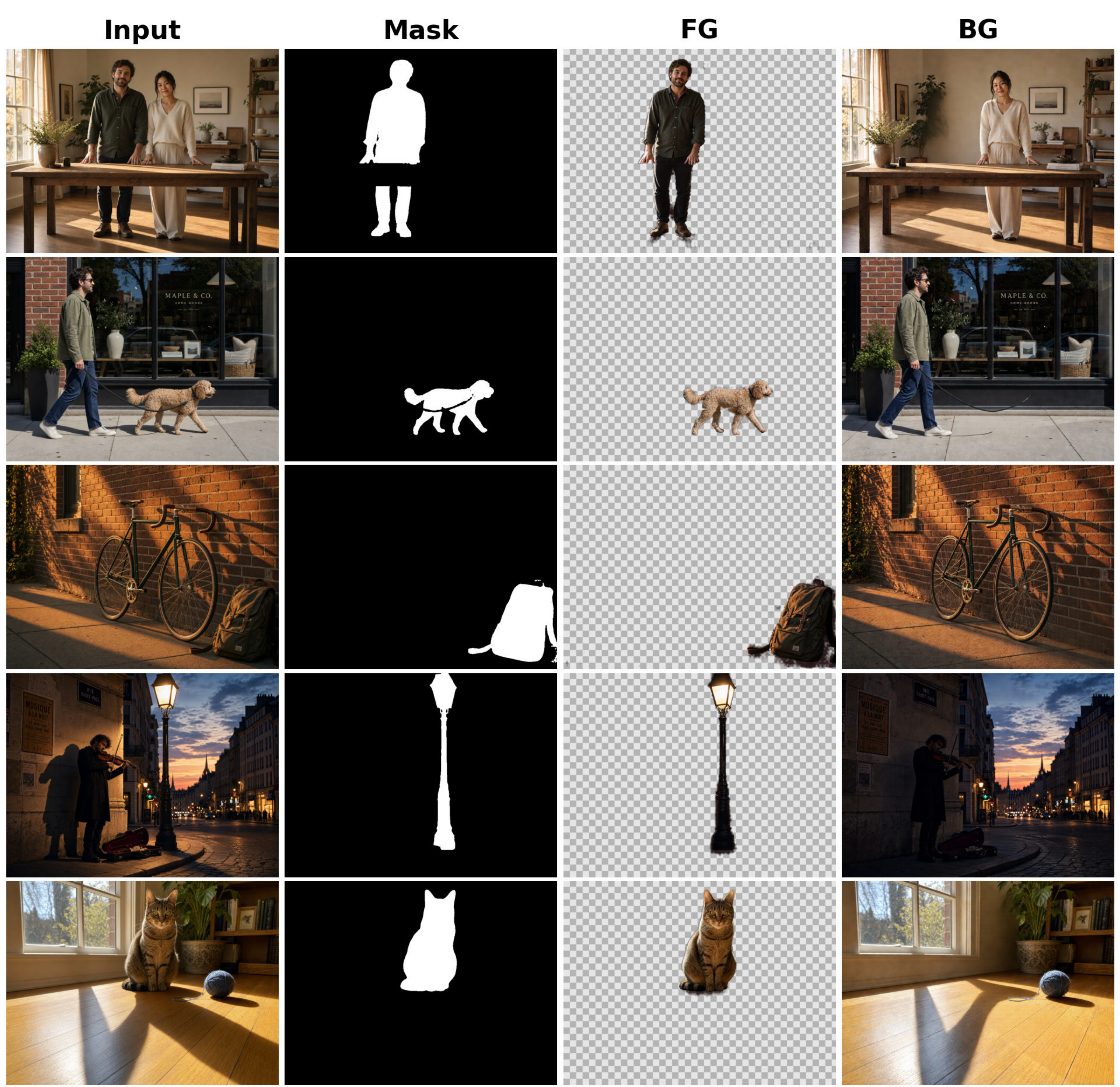}
  \caption{Amodal object extraction using our unified model.}
  \label{fig:decomp_blendermix}
\end{figure*}

\begin{figure*}[p]
  \centering
  \includegraphics[width=\linewidth,height=0.9\textheight,keepaspectratio]{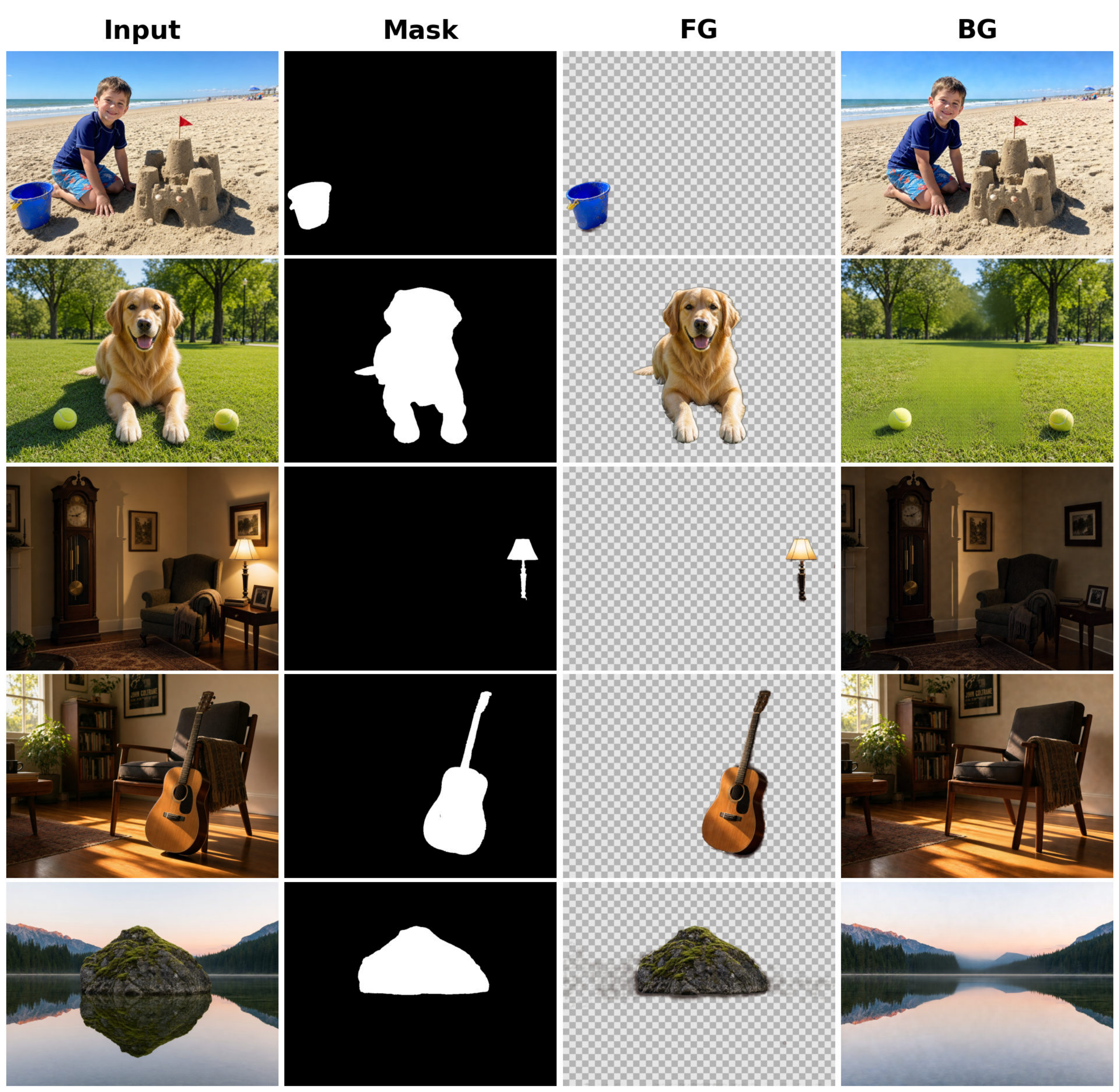}
  \caption{More comparisons.}
\end{figure*}

\begin{figure*}[p]
  \centering
  \includegraphics[width=\linewidth,height=0.9\textheight,keepaspectratio]{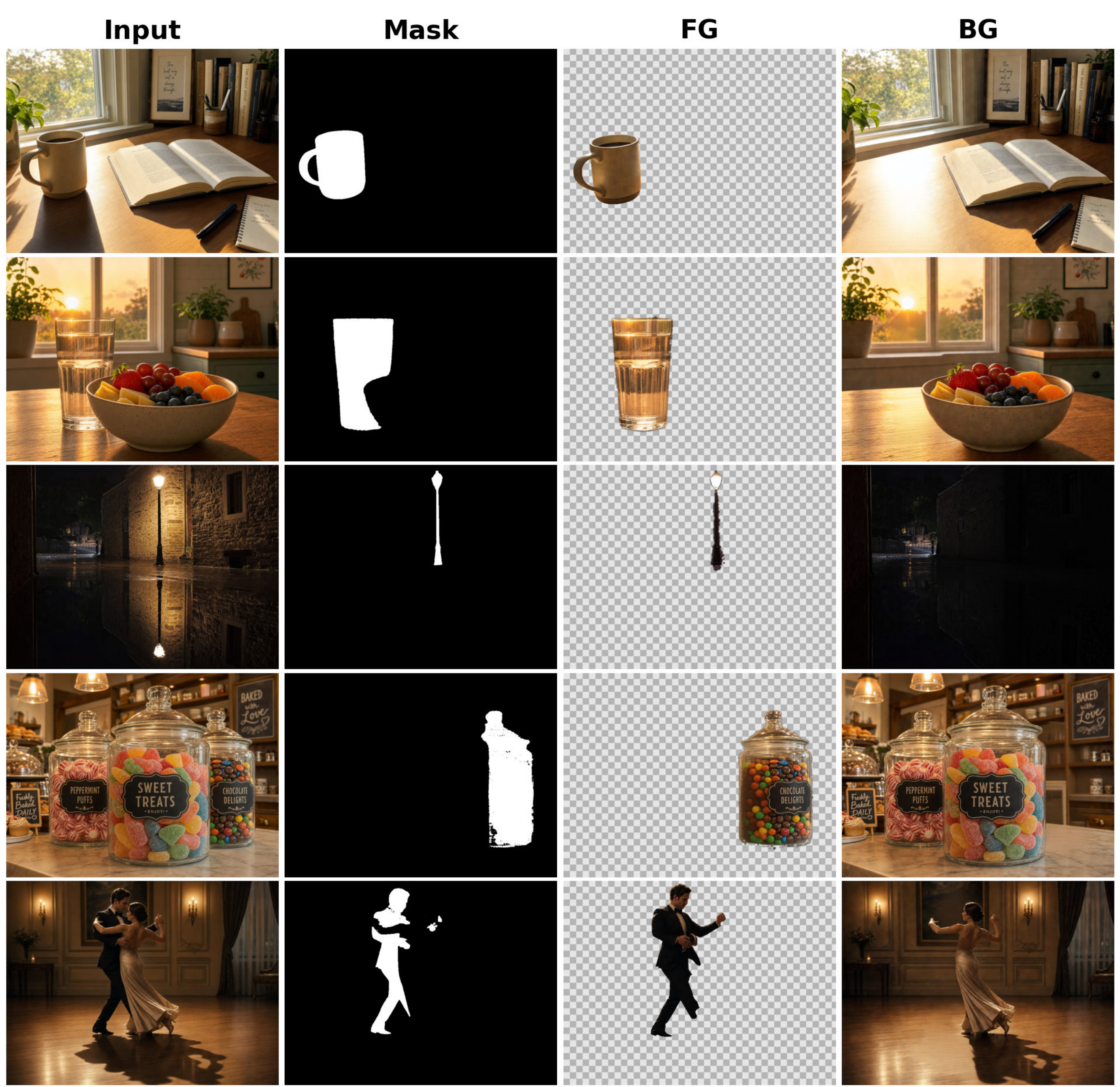}
  \caption{Some more examples on object extraction using our model.}
  \label{fig:decomp_control_sam}
\end{figure*}

\begin{figure*}[p]
  \centering
  \includegraphics[width=\linewidth,height=0.9\textheight,keepaspectratio]{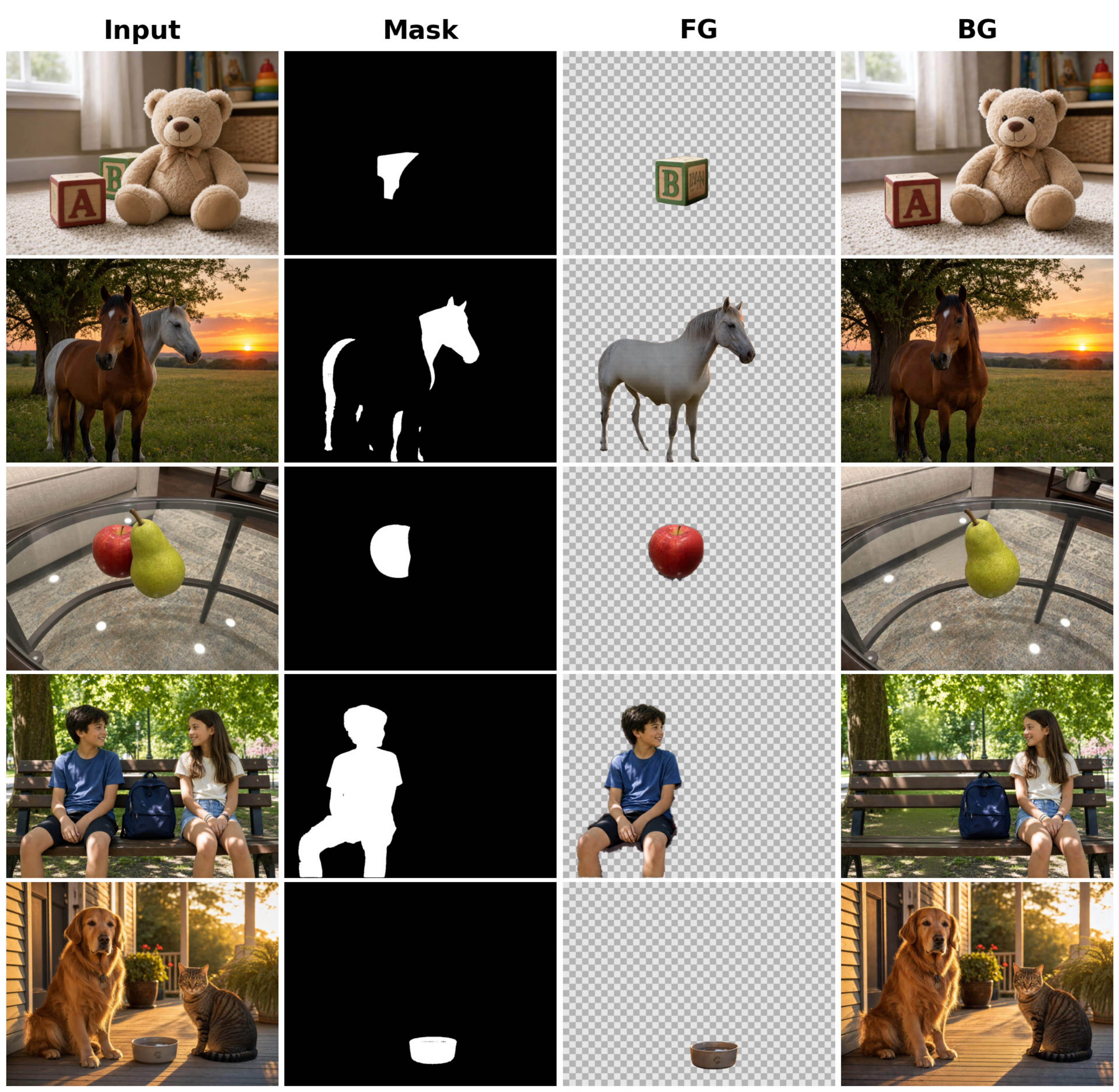}
  \caption{More comparisons.}
\end{figure*}

\begin{figure*}[p]
  \centering
  \includegraphics[width=\linewidth,height=0.9\textheight,keepaspectratio]{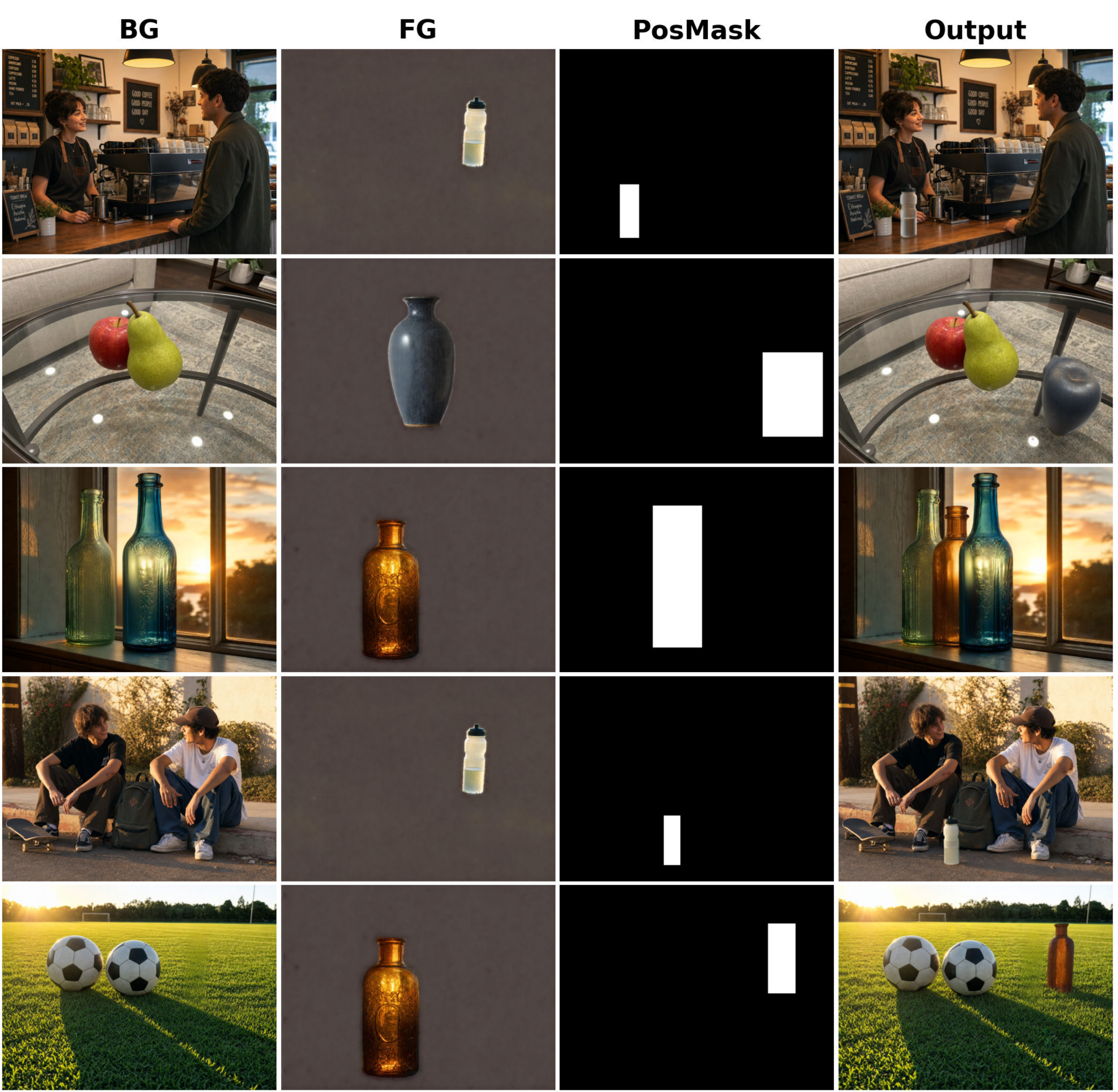}
  \caption{Qualitative examples on object insertion across different scenes and perspectives.}
  \label{fig:insertion_showcase}
\end{figure*}

\begin{figure*}[p]
  \centering
  \includegraphics[width=\linewidth,height=0.9\textheight,keepaspectratio]{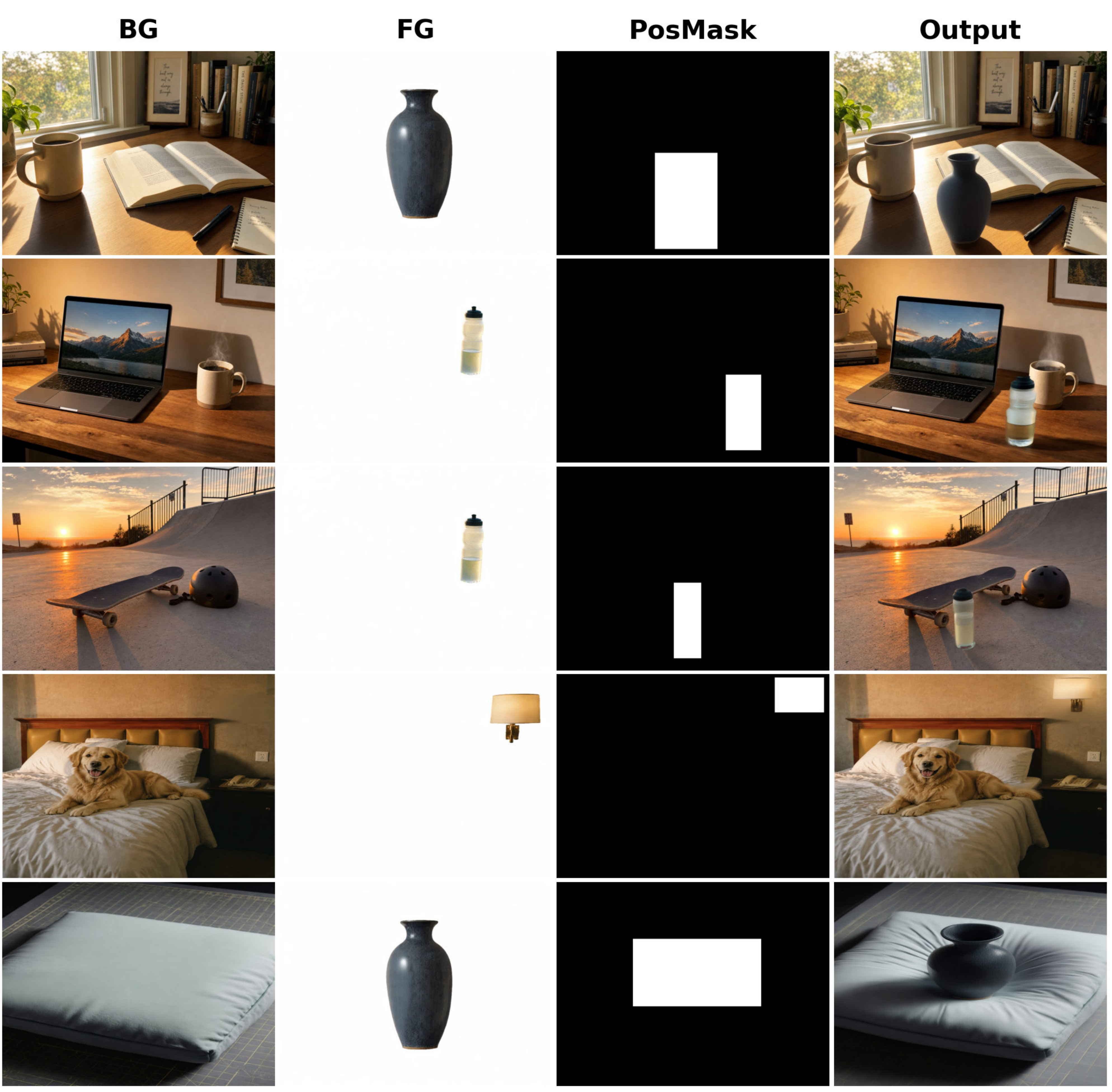}
  \caption{More comparisons.}
\end{figure*}

\begin{figure*}[p]
  \centering
  \includegraphics[width=\linewidth,height=0.9\textheight,keepaspectratio]{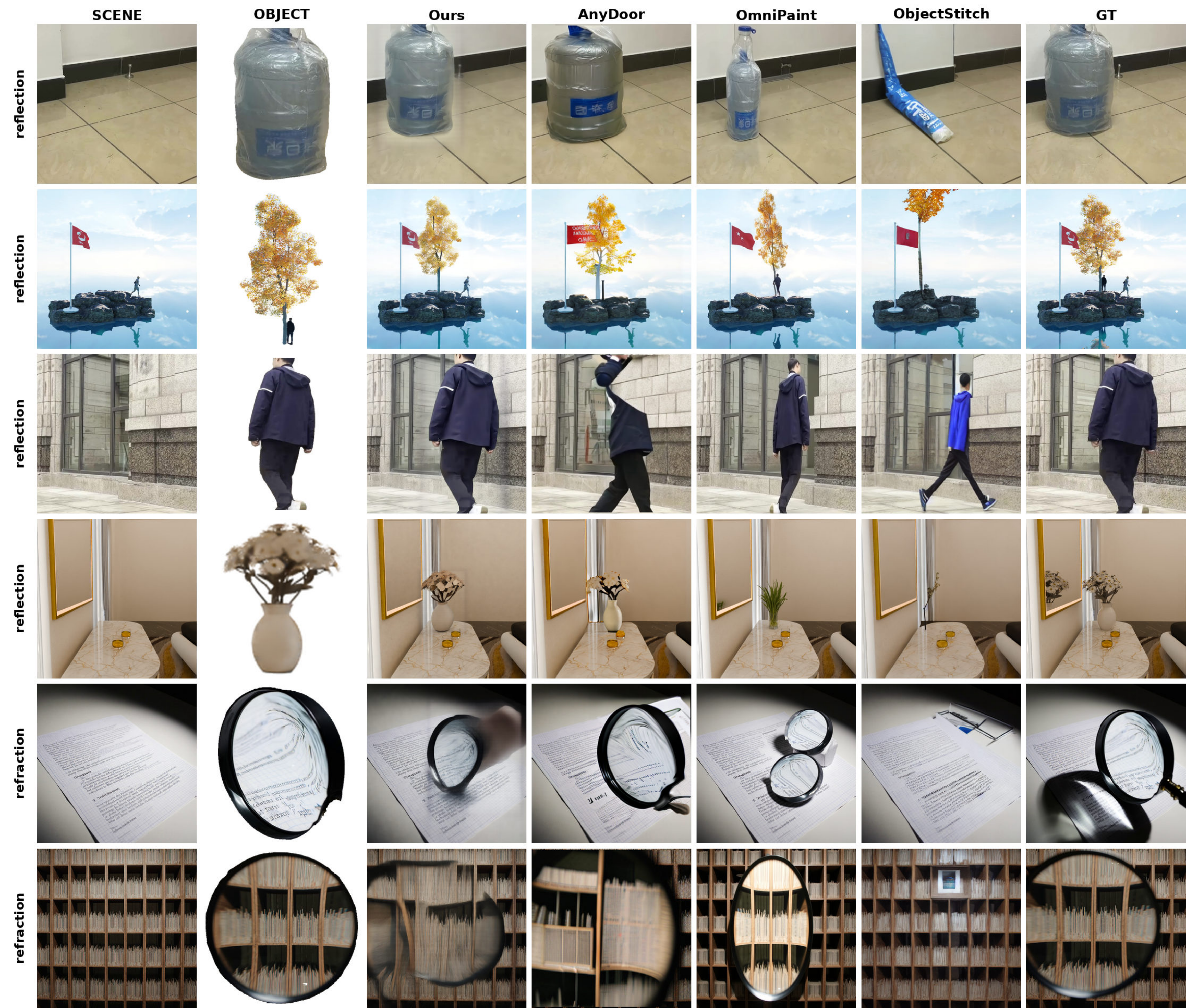}
  \caption{More comparisons.}
\end{figure*}

\begin{figure*}[p]
  \centering
  \includegraphics[width=\linewidth,height=0.9\textheight,keepaspectratio]{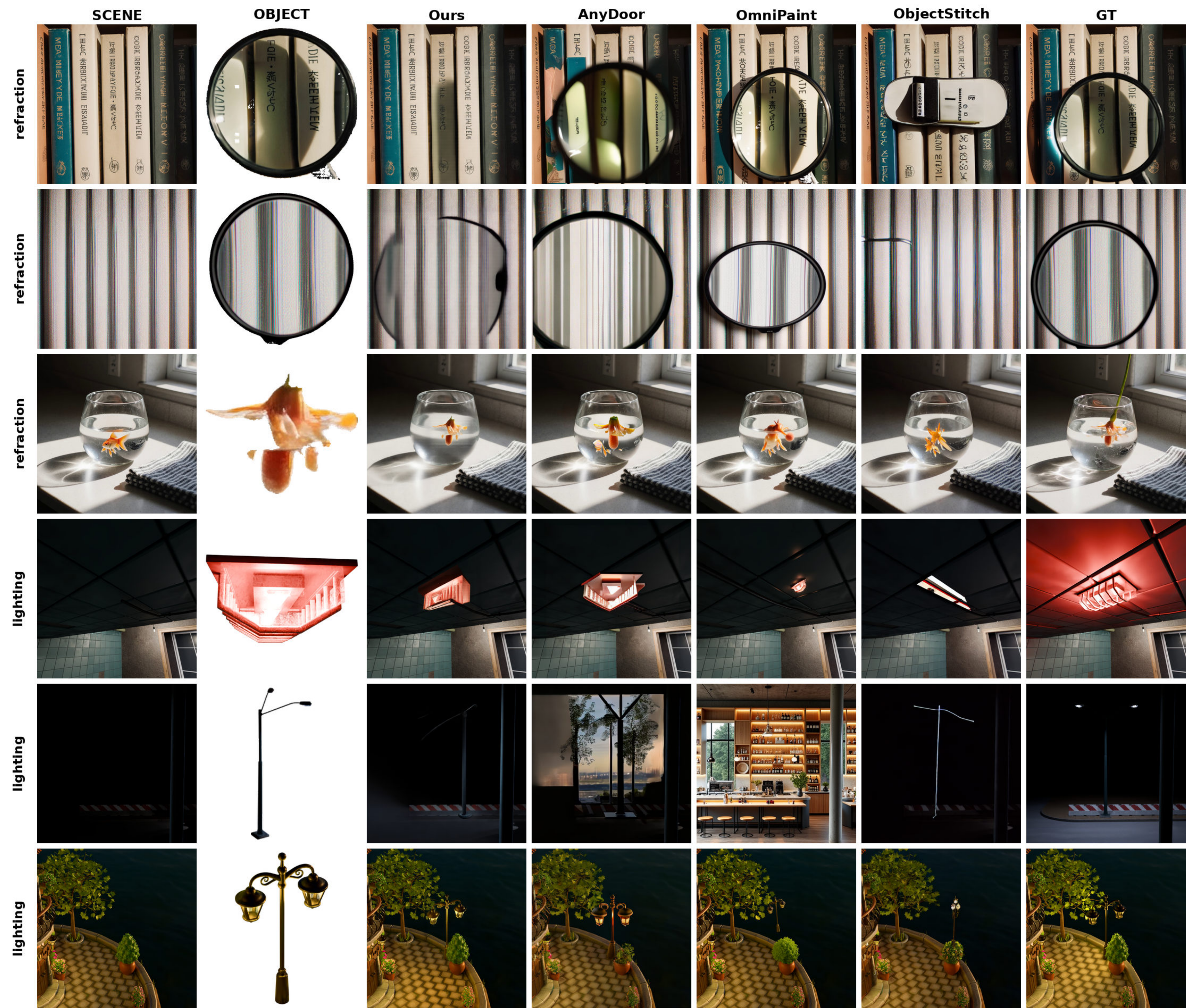}
  \caption{More comparisons.}
\end{figure*}

\begin{figure*}[p]
  \centering
  \includegraphics[width=\linewidth,height=0.9\textheight,keepaspectratio]{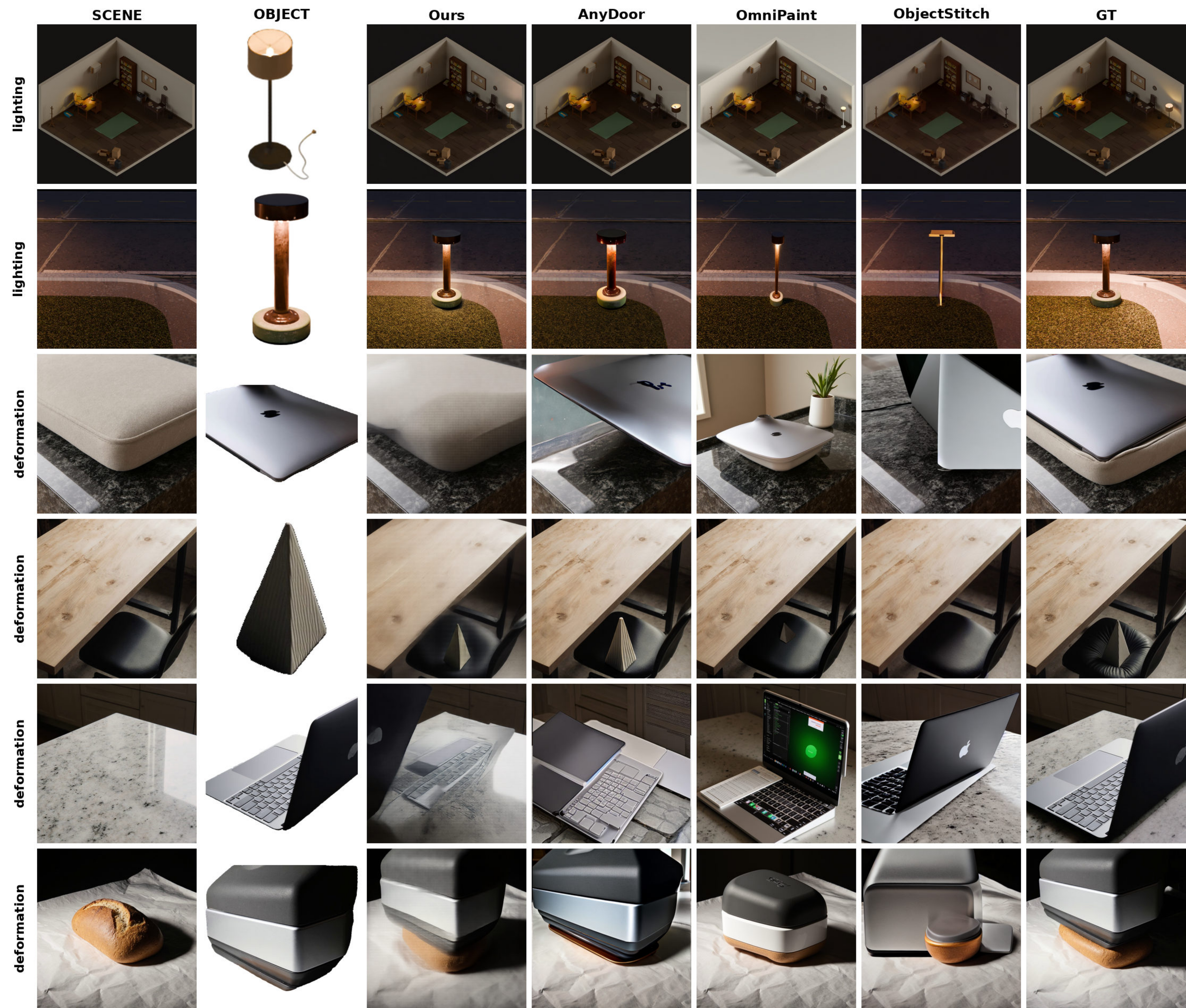}
  \caption{More comparisons.}
\end{figure*}

\begin{figure*}[p]
  \centering
  \includegraphics[width=\linewidth,height=0.9\textheight,keepaspectratio]{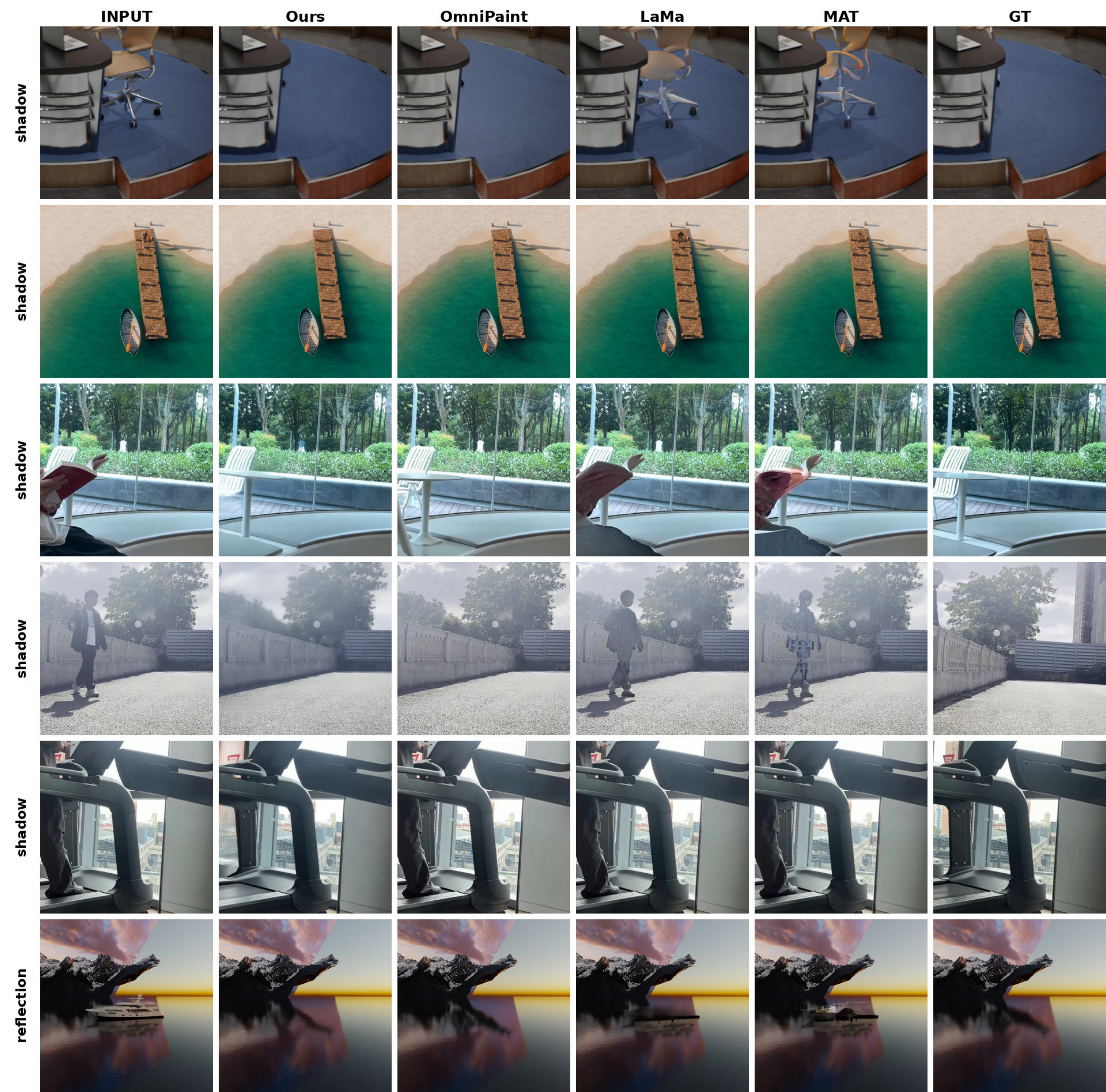}
  \caption{Effect-aware object removal on the curated set, grouped by
  effect (rows). Columns: \textbf{input} (object + its effect present),
  \textbf{Ours}, \textbf{OmniPaint}, \textbf{LaMa}, \textbf{MAT}, and
  the \textbf{ground-truth} clean background. Our model removes both the object
  and its physical effect (shadow, cast light, refraction/reflection, surface
  deformation) and reconstructs the background to match the ground truth,
  whereas the classical inpainters tend to leave the object or its effect behind.}
  \label{fig:rebal_removal_gallery}
\end{figure*}

\begin{figure*}[p]
  \centering
  \includegraphics[width=\linewidth,height=0.9\textheight,keepaspectratio]{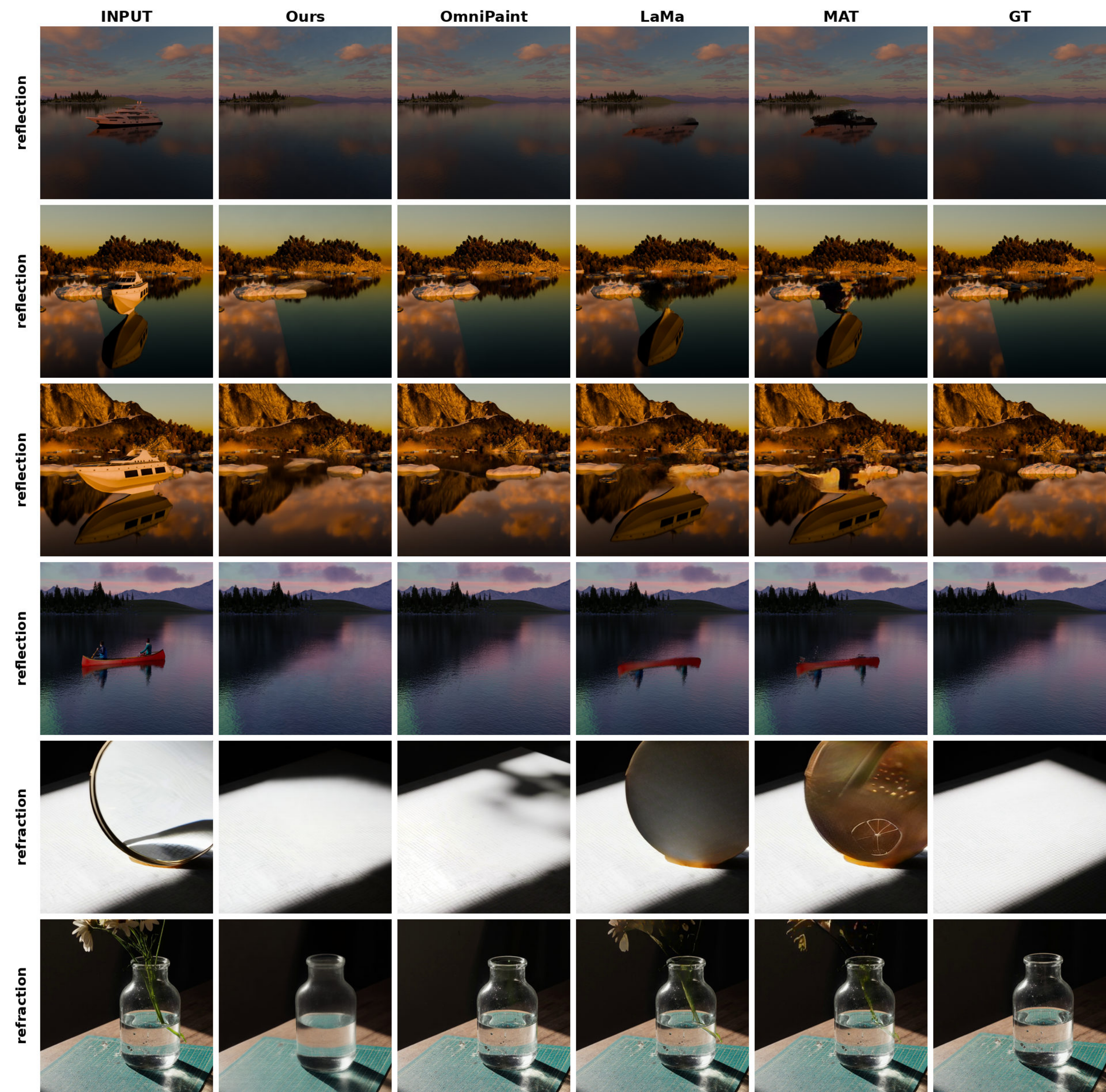}
  \caption{More comparisons.}
\end{figure*}

\begin{figure*}[p]
  \centering
  \includegraphics[width=\linewidth,height=0.9\textheight,keepaspectratio]{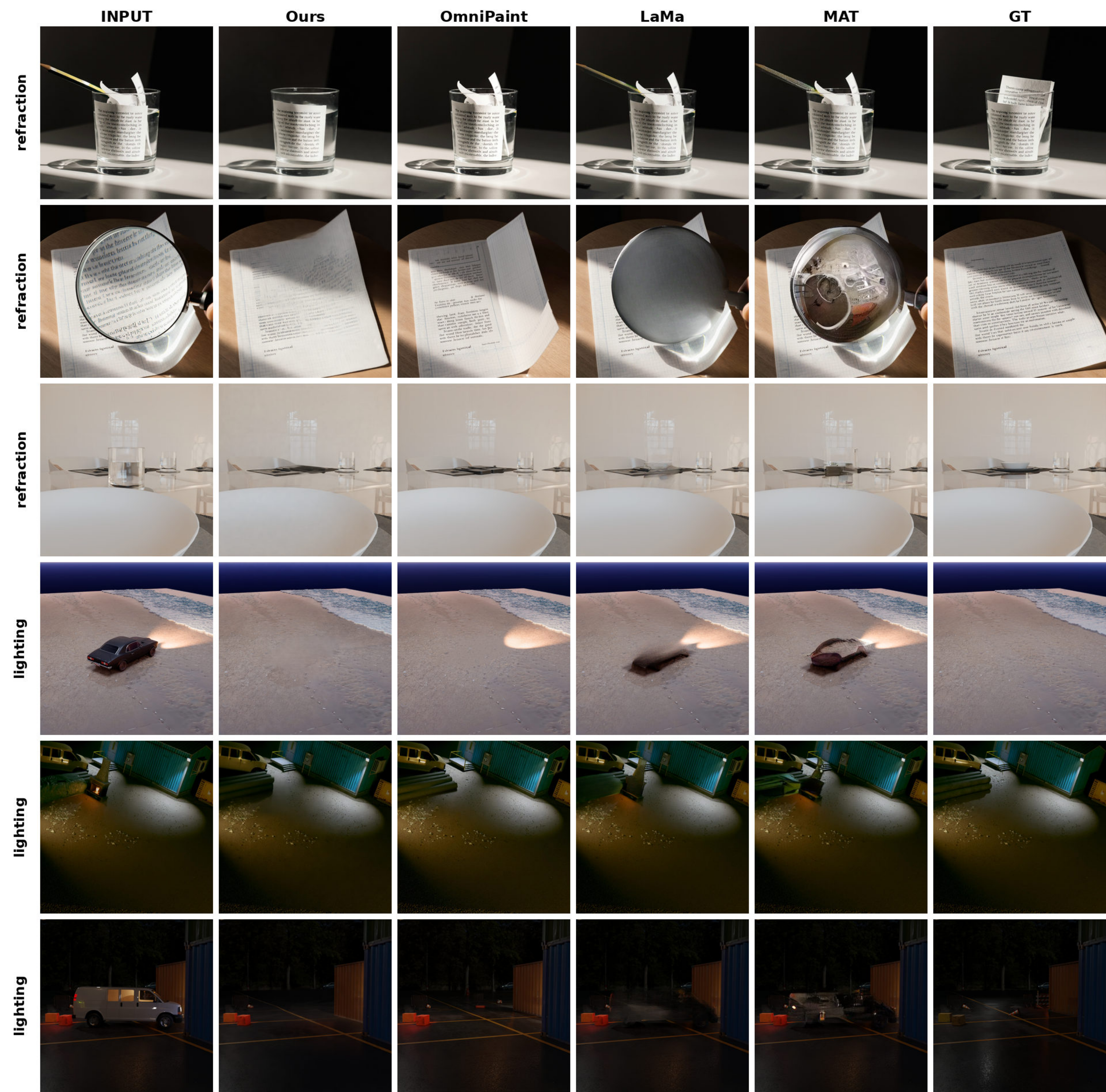}
  \caption{More comparisons.}
\end{figure*}

\begin{figure*}[p]
  \centering
  \includegraphics[width=\linewidth,height=0.9\textheight,keepaspectratio]{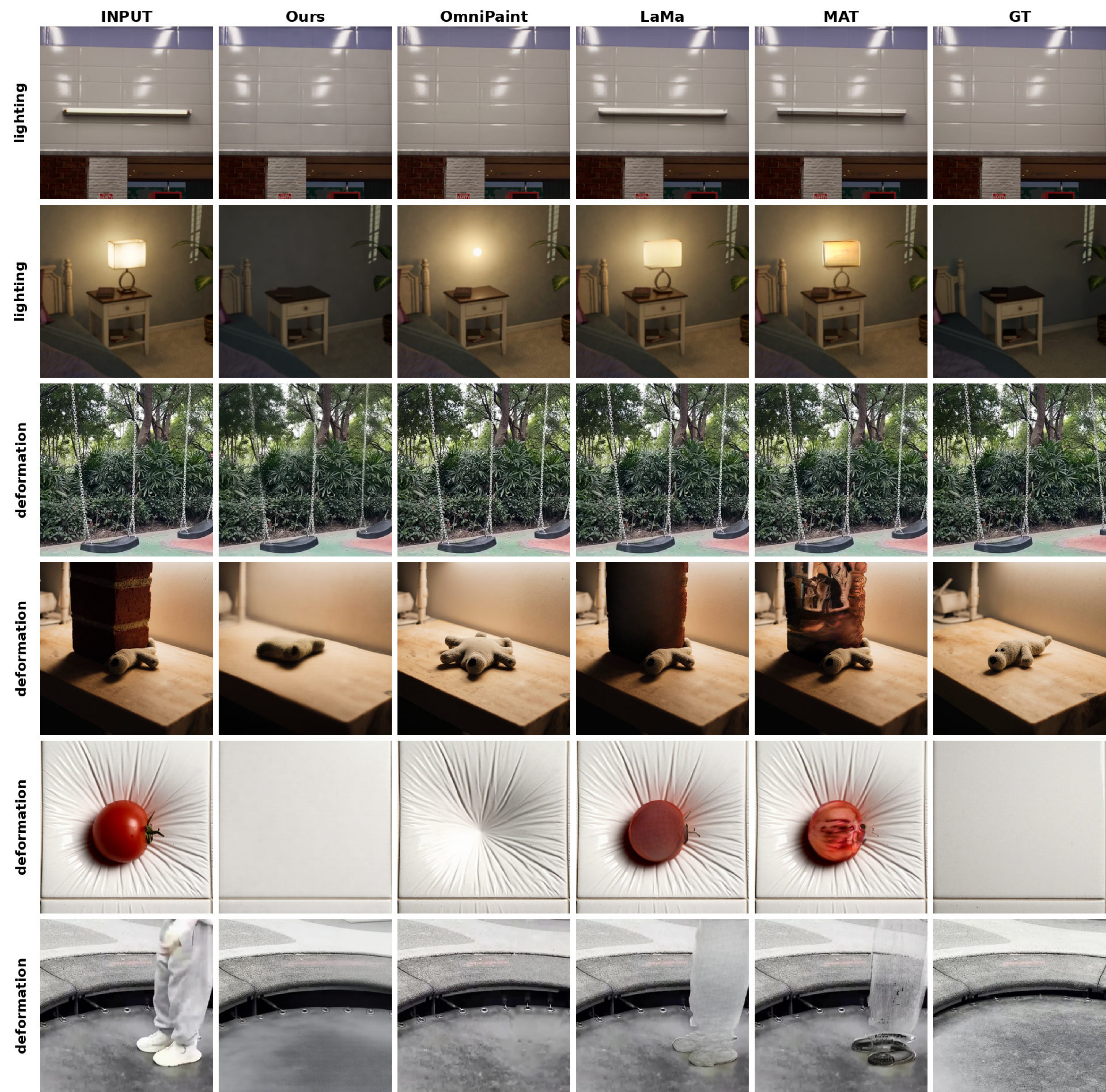}
  \caption{More comparisons.}
\end{figure*}

\begin{figure*}[p]
  \centering
  \objmovegallery{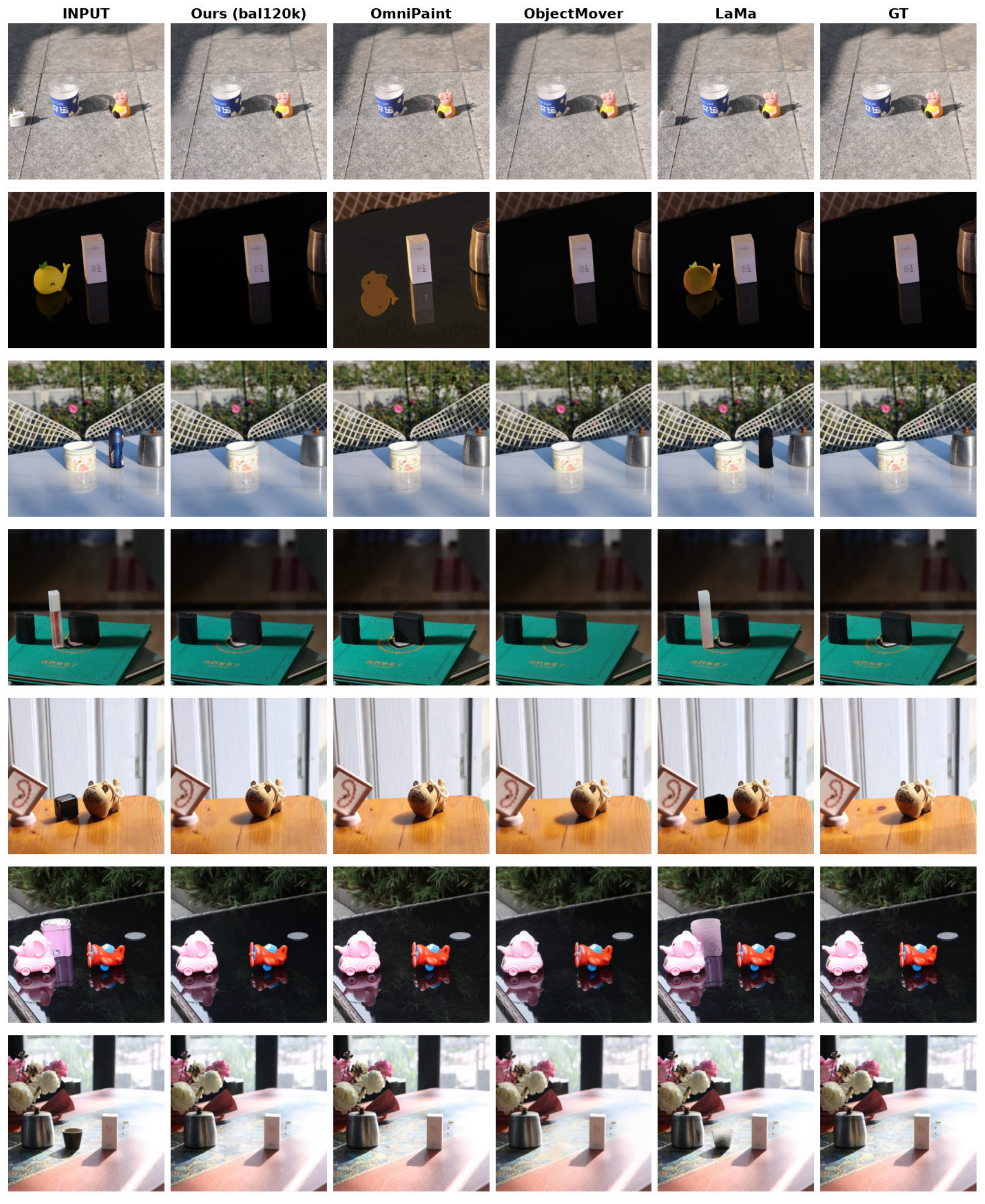}
  \caption{Object removal on the real two-shot \textbf{ObjMove-A} set. Columns:
  \textbf{input} (object present), \textbf{Ours}, \textbf{OmniPaint},
  \textbf{ObjectMover}, \textbf{LaMa}, and the \textbf{ground-truth} clean
  shot. On in-the-wild photographs our model cleanly removes the object and its
  shadow, on par with OmniPaint and ahead of the specialist ObjectMover and the
  classical inpainter LaMa.}
  \label{fig:objmove_removal_gallery}
\end{figure*}

\begin{figure*}[p]
  \centering
  \objmovegallery{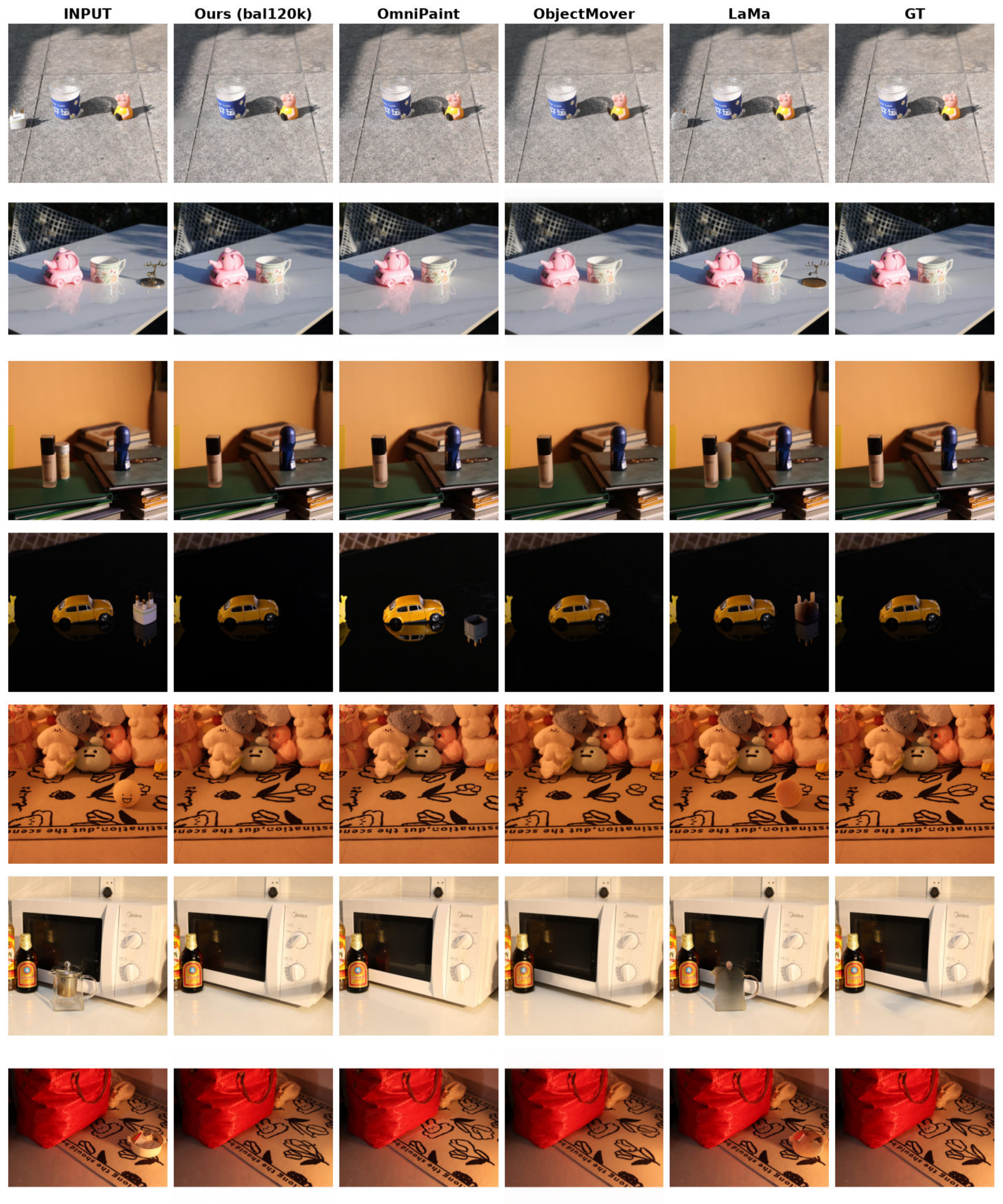}
  \caption{More comparisons.}
\end{figure*}

\begin{figure*}[p]
  \centering
  \objmovegallery{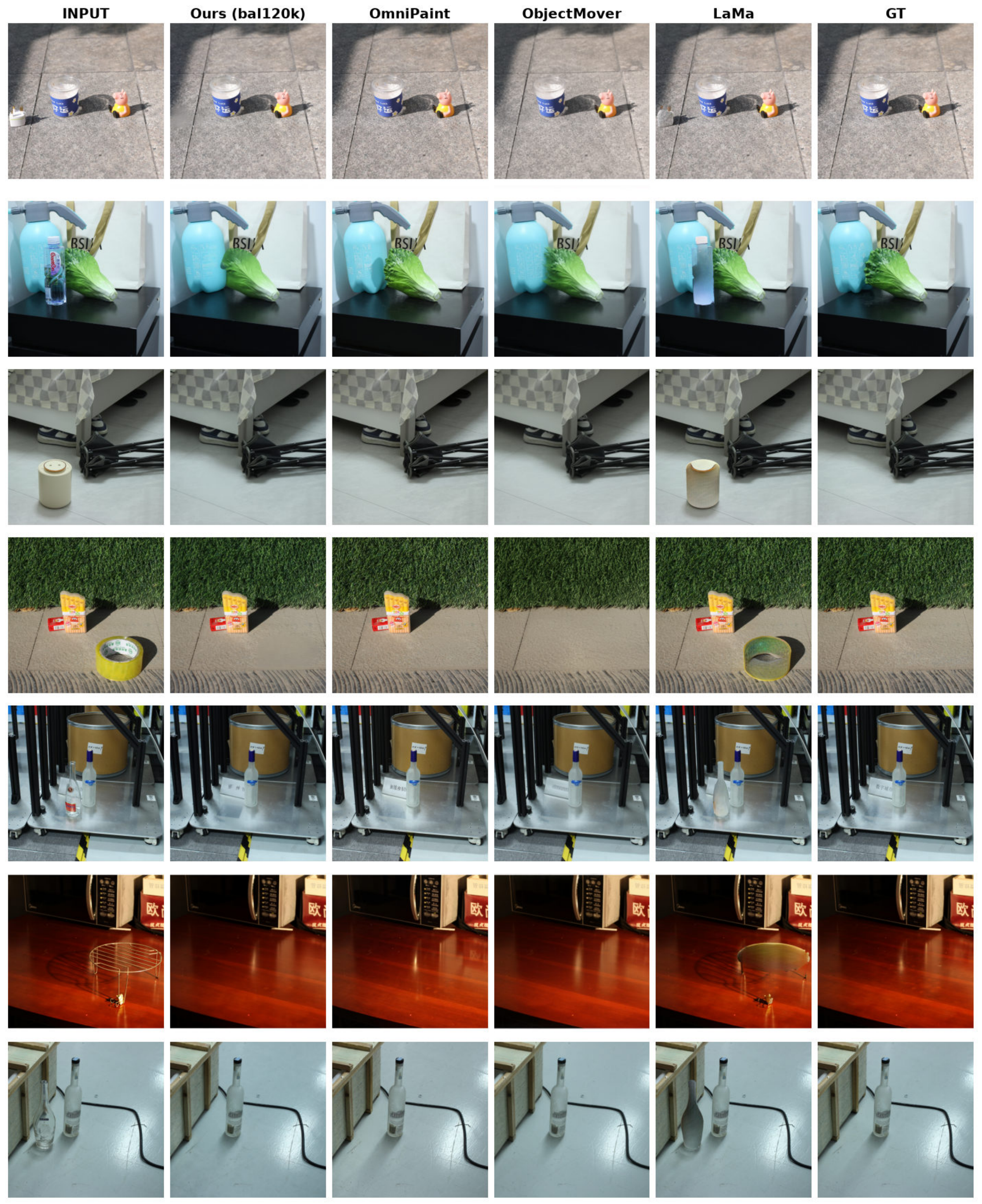}
  \caption{More comparisons.}
\end{figure*}

\begin{figure*}[p]
  \centering
  \objmovegallery{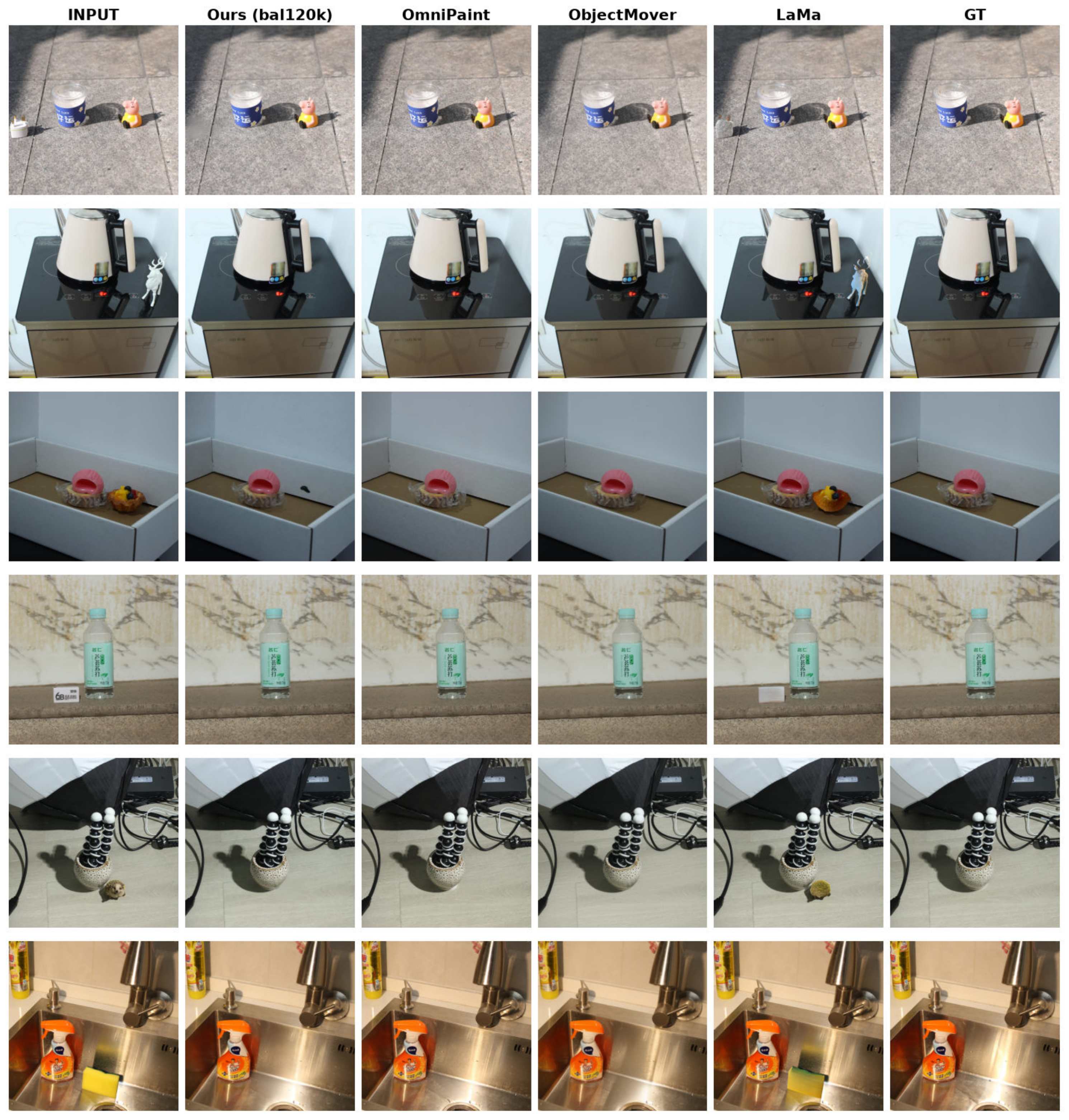}
  \caption{More comparisons.}
\end{figure*}

\clearpage

\end{document}